\def\isarxiv{1}
\documentclass[11pt]{article}

\usepackage[T1]{fontenc}
\usepackage[utf8]{inputenc}
\usepackage{lmodern}
\usepackage{iftex}
\ifPDFTeX
  \usepackage[activate={true,nocompatibility},final]{microtype}
\else
  \usepackage[protrusion=true,final]{microtype}
\fi

\usepackage[letterpaper,margin=1in]{geometry}
\usepackage{amsmath,amssymb,amsfonts,amsthm,mathtools}
\usepackage{bm}
\allowdisplaybreaks
\usepackage{graphicx}
\usepackage{booktabs}
\usepackage{multirow,array}
\usepackage{colortbl}
\usepackage{xcolor}
\usepackage[font=small,labelfont=bf]{caption}
\usepackage{placeins}
\usepackage{float}
\usepackage{needspace}
\usepackage{titletoc}
\usepackage{algorithm}
\usepackage{algorithmic}
\usepackage{enumitem}
\setlist[itemize]{leftmargin=2.2em,itemsep=2pt,topsep=2pt}
\setlist[enumerate]{leftmargin=2.2em,itemsep=2pt,topsep=2pt}

\definecolor{ourblue}{RGB}{232,243,252}
\definecolor{ourbluedeep}{RGB}{216,235,250}
\definecolor{failred}{RGB}{253,238,238}
\definecolor{hdrgray}{RGB}{244,246,249}
\definecolor{LinkColor}{rgb}{0.10,0.40,0.75}
\definecolor{CiteColor}{rgb}{0.70,0.25,0.20}
\definecolor{UrlColor}{rgb}{0.20,0.50,0.50}

\newcommand{\pmerr}[1]{{\scriptsize$\pm$#1}}
\newcommand{\icmlvspace}[1]{}
\newcommand{\figcapgap}[1]{\vspace{-0.15em}}

\usepackage[round,sort&compress]{natbib}
\usepackage{xurl}
\usepackage{hyperref}
\hypersetup{
  colorlinks=true,
  linkcolor=LinkColor,
  citecolor=CiteColor,
  urlcolor=UrlColor,
  breaklinks=true,
  bookmarksnumbered=true,
  pdftitle={When Faster Tokens Slow Down Reasoning: Exact-Decode Early Stopping Beyond Per-Token Approximation},
  pdfauthor={Chiwun Yang, Xiaoyu Li}
}
\usepackage{bookmark}

\let\origaddcontentsline\addcontentsline

\theoremstyle{plain}
\newtheorem{theorem}{Theorem}[section]
\newtheorem{proposition}[theorem]{Proposition}

\newtheorem{corollary}[theorem]{Corollary}
\theoremstyle{definition}

\theoremstyle{remark}


\title{When Faster Tokens Slow Down Reasoning:\\
Exact-Decode Early Stopping Beyond Per-Token Approximation}

\author{%
Chiwun Yang\thanks{\texttt{christiannyang37@gmail.com}. City University of Hong Kong.}
\and
Xiaoyu Li\thanks{\texttt{xiaoyu.li2@unsw.edu.au}. University of New South Wales.}
}
\date{}

\begin{document}
\maketitle

\begin{abstract}
Approximate inference methods such as sparse attention and quantization accelerate single decoding steps, yet often make reasoning models write longer chains until derivations hit token limits and lose accuracy. We prove an exact formula linking step-level errors to chain length and accuracy: when approximation nudges a model to extend its derivation, extra steps compound geometrically, erasing per-token speedups and leaving inference slower and less accurate. Real-GPU evaluations confirm longer traces, multiplied truncations, and stagnant or slower time per correct answer. This motivates keeping intermediate reasoning exact, deciding only when to stop, and reinvesting freed KV memory into larger batches. Because prompting an answer mid-thought makes models finish eagerly even on wrong guesses, \textsc{ContraStop} tests whether stopping survives swapping in a competing answer, calibrated on online stopping points. Across five benchmarks and four models under one fixed setup, \textsc{ContraStop} sharply cuts tokens and truncations while preserving accuracy for multi-fold speedup.
\end{abstract}

\icmlvspace{-0.2em}
\section{Introduction}
\label{sec:intro}

Test-time reasoning models generate thousands of intermediate tokens inside \texttt{<think>} blocks before answering~\citep{openai2024o1,deepseek2025r1,yang2025qwen3}. Longer chains boost accuracy on hard math, science, and coding tasks~\citep{wei2022cot,snell2025scaling}, yet strain KV memory and latency under continuous batching~\citep{yu2022orca,kwon2023vllm}. The standard fix accelerates \emph{each decoding step} via sparse key--value (KV) attention~\citep{tang2024quest,sun2026resa,guan2026sparserepairer}, low-bit quantization~\citep{liu2024kivi,lian2026quantizationinflates}, expert pruning~\citep{zeng2026fewerexperts}, or relaxed speculative decoding~\citep{wang2026acceptance}.

\begin{figure*}[t]
  \centering
  \includegraphics[width=0.89\textwidth]{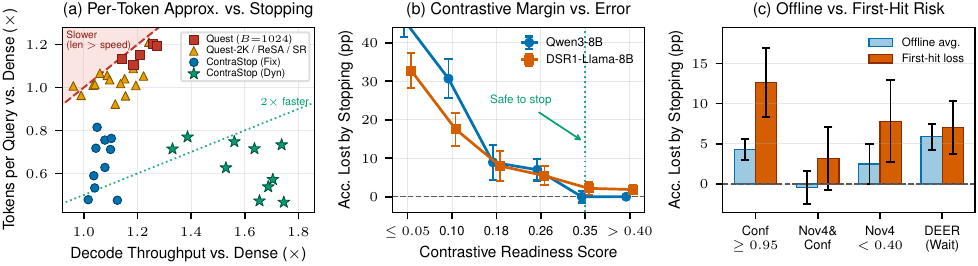}
  \figcapgap{-0.35em}
  \caption{\textbf{Why per-token approximation stalls and how exact-decode early stopping breaks through.} \textbf{(a)}~Real-GPU decode throughput vs.\ tokens per query across five sparse-attention and ten stopping suites: approximation stalls near or inside the slower zone, whereas exact-decode \textsc{ContraStop} with dynamic KV batching reaches multi-fold gains. \textbf{(b)}~Swapping in a competing answer drives stopping error toward zero ($\pm 1\text{ SE}$). \textbf{(c)}~Offline averages understate loss on the first online trigger.}
  \label{fig:mechanisms}
  \icmlvspace{-0.45em}
\end{figure*}

Yet a counterintuitive failure recurs: \textbf{faster tokens often produce slower, less accurate reasoning}. On real GPUs across math and science benchmarks (Figure~\ref{fig:mechanisms}(a), Table~\ref{tab:approx}), sparse KV attention (\textsc{Quest}) speeds up per-token decoding yet makes the model miss earlier context and second-guess itself. Chains lengthen, token-limit truncations double or triple, accuracy drops, and wall-clock time per correct answer finishes worse than exact dense decoding on every benchmark. Periodic KV repair (\textsc{ReSA}, \textsc{SparseRepairer}) curbs length growth but adds overhead, leaving little or no net speedup.

Why does per-step acceleration backfire? Because reasoning is autoregressive, tiny perturbations nudge derivations into extra verification loops decoded under the same approximation, compounding geometrically until per-token gains vanish. Hard problems pay the steepest tax: long chains outgrow sparse budgets and sit closest to the token limit, turning length inflation directly into truncation and lost accuracy (formalized in Section~\ref{sec:theory}).

This motivates the opposite serving principle: \textbf{keep every intermediate reasoning step exact} and decide only \textbf{when to stop}. Trimming redundant tails saves tokens and releases paged KV memory so waiting requests enter concurrently, multiplying GPU throughput without altering any intermediate token.

Turning exact-decode early stopping into reliable wall-clock speedups faces three obstacles that defeat existing heuristics~\citep{muennighoff2025s1,wang2025nowait,yang2026deer,fu2025dynasor,song2026thinkbrake}:
\begin{enumerate}[itemsep=0.5pt,topsep=1.5pt]
\item \textbf{Suppressed closing tokens.} Inside \texttt{<think>}, models suppress \texttt{</think>} until the final token (Appendix Figure~\ref{fig:app-cliff}), blocking passive monitors.
\item \textbf{Eager closing on unfinished guesses.} Prompting an answer mid-thought makes models close eagerly even on wrong guesses; swapping in a competing answer cancels this bias (Figure~\ref{fig:mechanisms}(b)).
\item \textbf{Online risk mismatch under static batches.} Averaging error across checkpoints hides higher loss at the \emph{first} online trigger (Figure~\ref{fig:mechanisms}(c)), while static batches leave freed KV memory idle.
\end{enumerate}

\paragraph{Our contributions.}
\begin{itemize}[itemsep=0.5pt,topsep=1pt,leftmargin=1.15em]
\item \textbf{Theory of why approximation backfires and when to stop (Section~\ref{sec:theory}).} We prove an exact formula linking step-level errors to chain length and accuracy, explain why hard problems suffer most, and derive the conditions for safe online stopping and dynamic batching speedups.
\item \textbf{Real-GPU confirmation across approximation methods (Table~\ref{tab:approx}).} Sparse KV attention and INT4 quantization inflate tokens and multiply truncations on real GPUs, leaving little or no net speedup or lowering accuracy.
\item \textbf{The \textsc{ContraStop} framework (Sections~\ref{sec:method}--\ref{sec:experiments}).} Derived directly from our theory, we keep intermediate decoding exact, swap in a competing answer to filter premature stops, and batch waiting queries into freed KV memory for multi-fold accuracy-preserving speedups across five benchmarks and two GPUs.
\end{itemize}

\section{Why Per-Token Approximation Backfires}
\label{sec:theory}
\icmlvspace{-0.3em}

We analyze test-time reasoning acceleration on a shared finite prefix tree capped at length $H$ (complete proofs appear in Appendix~\ref{app:proofs}). Fix a problem and model. Let $\pi_0(\cdot \mid h)$ denote exact unmodified decoding at prefix $h$ (including normal termination), with expected output length $m_0$ and error probability $R_0 = 1 - p_0$. Let $\pi_x(\cdot \mid h)$ denote any modified policy (such as sparse attention, quantization, or early stopping) with prefix visit probability $\nu_x(h)$, expected length $m_x$, and error $R_x$.

\subsection{Length Inflation Under Step-Level Perturbation}
\icmlvspace{-0.25em}

To measure how a local change alters the rest of a derivation, let $V_L(hv)$ and $V_r(hv)$ denote the counterfactual expected total length and final error after outputting token $v$ at prefix $h$ and finishing under $\pi_0$. Define total trajectory shift $B(x) = \sum_h \nu_x(h)\,\mathrm{TV}(\pi_x(\cdot \mid h), \pi_0(\cdot \mid h))$, average per-step shift $e = B(x)/m_x$, and directional length impact
\[
b = \frac{\sum_h \nu_x(h)\langle \pi_x(\cdot \mid h) - \pi_0(\cdot \mid h),\, V_L(h\cdot)\rangle}{B(x)},
\]
with $a$ defined identically using $V_r$ in place of $V_L$. Intuitively, $b$ is the expected extra tokens added per unit shift ($b > 0$ lengthens, $b < 0$ shortens) and $a$ is the matching error change.

\begin{theorem}[Autoregressive Length-Response Law]
\label{thm:length-response}
For any modified policy $\pi_x$ with $B(x) > 0$ on the common finite prefix tree (matched prefill and per-step decode speedup $s > 0$), expected length and final error satisfy identically
\[
m_x = \frac{m_0}{1 - eb},
\qquad
R_x - R_0 = \frac{m_0 e a}{1 - eb}.
\]
Hence $\pi_x$ reduces decode time ($T_x < T_0$) within error tolerance $\delta \ge 0$ if and only if
\[
e b < 1 - \frac{1}{s},
\qquad
m_0 e a \le \delta (1 - e b).
\]
Whenever $e b > 1 - 1/s$ and $a > 0$, the method becomes both slower and less accurate than exact decoding.
\end{theorem}

\textit{Proof sketch.} Because $V_L$ satisfies the $\pi_0$ Bellman recursion at internal prefixes, summing one-step increments telescopes to $m_x - m_0 = B(x)b = m_x eb$, yielding $m_x = m_0/(1 - eb)$; replacing length by error gives the error identity, and comparing $m_x/s$ to $m_0$ sets the speedup threshold.

Unlike fixed-length single-step bounds, Theorem~\ref{thm:length-response} holds identically for arbitrary non-Markovian autoregressive policies without distributional assumptions. The factor $(1 - eb)^{-1} = 1 + eb + (eb)^2 + \cdots$ reflects geometric compounding: each perturbed step adds $eb$ fractional length decoded under the same approximation. Even approximations that help at tiny strength invert as strength $x$ grows:

\begin{corollary}[Two-Sided Crossover Under Smooth Perturbation]
\label{cor:crossover}
For a smooth family $\pi_x$ ($x \in [0, X]$) with relative decode time $F_T(x) = m_x/m_0 - s(x)$ and error gap $F_R(x) = R_x - R_0$, suppose initial gains $A_j = -F'_j(0) > 0$ face curvature $C_j = \tfrac{1}{2}F''_j(0) > 0$ with $|F'''_j| \le M_j$ (Appendix~\ref{app:proofs}). Then each $F_j$ ($j \in \{T, R\}$) has a unique crossover $x_j \in (0, X)$ satisfying
\begin{align*}
\frac{2 A_j}{C_j + \sqrt{C_j^2 + \tfrac{2}{3}M_j A_j}}
&\le x_j \\
&\le \frac{2 A_j}{C_j + \sqrt{C_j^2 - \tfrac{2}{3}M_j A_j}},
\end{align*}
separating favorable ($x < \min_j x_j$) from slower and less accurate ($x > \max_j x_j$) zones.
\end{corollary}

\begin{table*}[t]
\centering
\caption{Per-token sparse KV attention vs.\ exact dense attention on real GPUs ($\mathrm{mean} \pm \mathrm{SE}$; $S_{\mathrm{cor}}$ vs.\ Dense; all five suites in Appendix~\ref{app:sparse}). \textbf{Bold}/\underline{underline} mark top two; rose row marks the slower, less accurate regime ($S_{\mathrm{cor}} < 1.00\times$).}
\label{tab:approx}
\vspace{0.08em}
\scriptsize
\renewcommand{\arraystretch}{0.80}
\setlength{\tabcolsep}{2.8pt}
\resizebox{\textwidth}{!}{%
\begin{tabular}{lcccccccccccc}
\toprule
\rowcolor{hdrgray} Method & \multicolumn{4}{c}{\textbf{MATH-500} (Q3-8B, A100)} & \multicolumn{4}{c}{\textbf{GPQA-D} (Q3-8B, L40)} & \multicolumn{4}{c}{\textbf{GPQA-D} (DSR1-8B, L40)} \\
\cmidrule(lr){2-5} \cmidrule(lr){6-9} \cmidrule(lr){10-13}
\rowcolor{hdrgray}  & Acc (\%) $\uparrow$ & Tok (k) $\downarrow$ & Cap (\%) $\downarrow$ & $S_{\mathrm{cor}}$ ($\times$) $\uparrow$ & Acc (\%) $\uparrow$ & Tok (k) $\downarrow$ & Cap (\%) $\downarrow$ & $S_{\mathrm{cor}}$ ($\times$) $\uparrow$ & Acc (\%) $\uparrow$ & Tok (k) $\downarrow$ & Cap (\%) $\downarrow$ & $S_{\mathrm{cor}}$ ($\times$) $\uparrow$ \\
\midrule
Dense (Exact BF16) & \underline{95.60}\pmerr{0.92} & \textbf{5.18}\pmerr{0.18} & \textbf{4.60}\pmerr{0.94} & \underline{1.00}\pmerr{0.00} & \textbf{60.61}\pmerr{3.48} & \textbf{9.73}\pmerr{0.31} & \textbf{9.09}\pmerr{2.05} & 1.00\pmerr{0.00} & \textbf{47.47}\pmerr{3.56} & 8.64\pmerr{0.32} & 9.60\pmerr{2.10} & 1.00\pmerr{0.00} \\
\rowcolor{failred} Quest ($B{=}1024$) & 93.00\pmerr{1.14} & 5.86\pmerr{0.21} & 8.60\pmerr{1.26} & 0.98\pmerr{0.02} & 50.51\pmerr{3.56} & 11.22\pmerr{0.36} & 33.33\pmerr{3.36} & 0.87\pmerr{0.06} & 34.34\pmerr{3.38} & 9.56\pmerr{0.36} & 21.21\pmerr{2.91} & 0.77\pmerr{0.09} \\
Quest ($B{=}2048$) & 94.00\pmerr{1.06} & 5.47\pmerr{0.19} & 6.60\pmerr{1.11} & \textbf{1.01}\pmerr{0.02} & 57.07\pmerr{3.53} & 10.13\pmerr{0.34} & 17.17\pmerr{2.69} & \textbf{1.04}\pmerr{0.06} & \underline{44.44}\pmerr{3.54} & \underline{8.30}\pmerr{0.33} & 12.63\pmerr{2.37} & \textbf{1.13}\pmerr{0.11} \\
ReSA-32 ($B{=}1024$) & 94.80\pmerr{0.99} & 5.24\pmerr{0.18} & 5.20\pmerr{0.99} & \textbf{1.01}\pmerr{0.02} & 55.05\pmerr{3.54} & 9.92\pmerr{0.33} & 14.65\pmerr{2.52} & \underline{1.01}\pmerr{0.07} & 43.94\pmerr{3.54} & \textbf{7.97}\pmerr{0.30} & \textbf{6.57}\pmerr{1.77} & \underline{1.12}\pmerr{0.12} \\
SparseRepairer ($B{=}1024$) & \textbf{96.00}\pmerr{0.88} & \underline{5.22}\pmerr{0.18} & \underline{5.00}\pmerr{0.98} & 0.96\pmerr{0.02} & \underline{59.60}\pmerr{3.50} & \underline{9.87}\pmerr{0.33} & \underline{13.64}\pmerr{2.45} & \underline{1.01}\pmerr{0.06} & 38.38\pmerr{3.46} & 8.32\pmerr{0.32} & \underline{8.08}\pmerr{1.94} & 0.83\pmerr{0.08} \\
\bottomrule
\end{tabular}%
}
\end{table*}

\paragraph{Why hard problems pay the steepest tax.}
Theorem~\ref{thm:length-response} explains why approximation hurts hard problems far more than easy ones via three forces. First, short derivations finish locally before eviction or quantization errors accumulate; on long derivations, losing earlier results raises uncertainty and shifts mass toward repeated re-checking loops ($b > 0$). Second, absolute inflation $m_0 \cdot eb/(1-eb)$ and error growth $m_0 \cdot ea/(1-eb)$ scale with baseline length $m_0$, concentrating compounding on hard chains. Third, hard chains sit nearest the token limit $H$, so tail inflation directly truncates answers. In our controlled engine audit (Appendix~\ref{app:diff_strat}), the hardest problems drive sparse-attention token growth, and most items broken by \textsc{Quest} fail by hitting $H$, whereas INT4 loses accuracy via both truncation and step error ($a > 0$).

\paragraph{Real-GPU confirmation.}
Table~\ref{tab:approx} and Figure~\ref{fig:mechanisms}(a) confirm Theorem~\ref{thm:length-response} on real GPUs for \textsc{Quest}~\citep{tang2024quest}, \textsc{ReSA-32}~\citep{sun2026resa}, and \textsc{SparseRepairer}~\citep{guan2026sparserepairer} (full five-suite audit in Appendix~\ref{app:sparse}). Across every workload, \textsc{Quest} ($B{=}1024$) speeds up single steps yet inflates tokens, multiplies truncations two- to fourfold, lowers accuracy, and finishes slower per correct answer ($S_{\mathrm{cor}} < 1$), while wider budgets and KV repair leave little or no net speedup.

\subsection{Exact-Decode Stopping and Dynamic Batching}
\icmlvspace{-0.25em}

Theorem~\ref{thm:length-response} reveals a clean way out: keep every intermediate step \textbf{exact} ($e = 0$ inside \texttt{<think>}) so approximation cannot corrupt reasoning, and decide only when to stop so length response turns negative ($b < 0$). When a server processes $N$ queries using total logical tokens $W_\pi$ (thinking, final-answer, and discarded probe tokens combined) in wall-clock time $T_\pi$ at accuracy $p_\pi = \mathbb{E}[Y_\pi]$, its effective throughput is $q_\pi = W_\pi/T_\pi$. We evaluate serving efficiency by wall-clock \emph{seconds per correct answer}, $\mathrm{s/cor}(\pi) = (T_\pi/N)/p_\pi$, and speedup $S_{\mathrm{cor}}$ relative to unmodified full thinking $F$.

\begin{theorem}[Optimal Stopping Criterion and Serving Factorization]
\label{thm:factorization}
\textbf{(i) Value-of-continuing rule:} At prefix $h$ and serving state $z$, let $(Y_s, T_s)$ be accuracy and latency if we stop now and $(Y_c, T_c)$ if we continue. Define net continuation gain $G(h, z) = \Pr(Y_s{=}0, Y_c{=}1 \mid h, z) - \Pr(Y_s{=}1, Y_c{=}0 \mid h, z)$ (rescues minus overthinking damage) and marginal extra latency $\Delta T(h, z) = \mathbb{E}[T_c - T_s \mid h, z]$. Stopping maximizes $\mathbb{E}[Y - \lambda T]$ iff $G(h, z) \le \lambda\,\Delta T(h, z)$; minimizing $\mathrm{s/cor}$ sets the latency trade-off weight $\lambda^\star = p_{\pi^\star}/\bar{T}_{\pi^\star}$ (with $\bar{T}_\pi = T_\pi/N$).
\textbf{(ii) Exact serving factorization:} On matched hardware,
\[
S_{\mathrm{cor}} = \frac{W_0}{W_1} \cdot \frac{q_1}{q_0} \cdot \frac{p_1}{p_0}.
\]
Under quadratic decode cost $T(L) = \alpha L + \frac{\beta}{2}L^2$ ($\alpha,\beta > 0$) trimming length $L$ to $L' = L - D$, wall-clock speedup exceeds token reduction iff $\mathbb{E}[L'^2]/\mathbb{E}[L'] < \mathbb{E}[L^2]/\mathbb{E}[L]$, equivalently $\mathbb{E}[D(L + L')]/\mathbb{E}[D] > \mathbb{E}[L^2]/\mathbb{E}[L]$.
\end{theorem}

\textit{Proof sketch.} Differentiating $\mathrm{s/cor}(\epsilon)$ at $\epsilon = 0$ fixes $\lambda^\star = p_{\pi^\star}/\bar{T}_{\pi^\star}$. Substituting $T_i = W_i/q_i$ gives the factorization, and $\mathbb{E}[L'^2] = \mathbb{E}[L^2] - \mathbb{E}[D(L + L')]$ isolates the tail condition.

\begin{figure}[tb]
  \centering
  \includegraphics[width=\ifdefined\isarxiv 0.72\textwidth\else 0.90\columnwidth\fi]{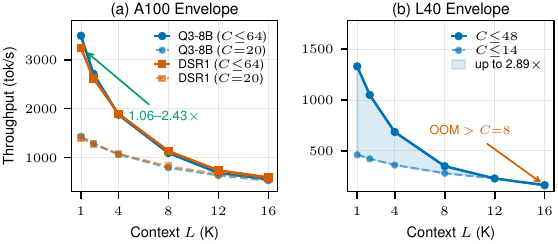}
  \figcapgap{-0.35em}
  \caption{\textbf{Static-concurrency FlashInfer decode throughput.} Throughput vs.\ context $L$ ($C{=}20$ vs.\ ${\le}64$ on A100; $C{\le}14$ vs.\ ${\le}48$ on L40).}
  \label{fig:throughput}
  \icmlvspace{-0.45em}
\end{figure}

Unlike fixed-cost token budgets, quadratic KV-bandwidth decode makes tail trimming super-linear: shorter chains cut token work ($W_0/W_1 > 1$) \emph{and} free KV pages so dynamic batching raises exact-attention throughput ($q_1/q_0$ up to $2.43\times$ on A100 and $2.89\times$ on L40; Figure~\ref{fig:throughput}).

\subsection{First-Hitting-Time Risk and Contrastive Verification}
\icmlvspace{-0.25em}

Deploying Theorem~\ref{thm:factorization} online faces two measurement traps: offline averages understate online stopping risk, and closing prompts trigger eager closing even on wrong guesses.

\begin{theorem}[First-Hitting-Time Identity and Curvature]
\label{thm:first-hit}
Let stopping indicator $A_t \in \{0,1\}$ be $\mathcal{F}_t$-measurable, let $\tau = \inf\{t : A_t = 1\}$ be the first trigger, and let $G_t = \mathbb{E}[Y_F - Y_t \mid \mathcal{F}_t]$. Online accuracy loss satisfies identically
\begin{align*}
R_\pi - R_F &= \textstyle\sum_t \Pr(\tau{=}t)\,\mathbb{E}[Y_F{-}Y_t \mid \tau{=}t] \\
&= \mathbb{E}[\mathbf{1}_{\tau < \infty} G_\tau].
\end{align*}
If $K$ checkpoints (losses $D_j = Y_F - Y_j$) fire independently with probability $x$, then $R(x) - R(0) = \mathbb{E}[\sum_{j=1}^{K} x(1-x)^{j-1} D_j]$, giving $R'(0) = \mathbb{E}[\sum_j D_j]$ and $R''(0) = -2\,\mathbb{E}[\sum_j (j-1) D_j]$.
\end{theorem}

\textit{Proof sketch.} Partitioning trajectories by $\{\tau = t\}$ and conditioning on $\mathcal{F}_t$ replaces $Y_F - Y_t$ by $G_t$, while independent triggers weight checkpoint $j$ by $x(1-x)^{j-1}$.

Offline checkpoint averages weight late converged steps equally, hiding much higher error at the earliest trigger $\tau$ (Figure~\ref{fig:mechanisms}(c)). Because natural \texttt{</think>} logits jump only on the last token (Appendix Figure~\ref{fig:app-cliff}), probing requires a closing cue $c$ and trial answer $\hat{a}$. The raw stop margin $r(h_t, c, \hat{a}) = z_{\texttt{</think>}} - \max_{v \ne \texttt{</think>}} z_v$ exposes why naive probing fails: syntactic cues raise $z_{\texttt{</think>}}$ even when $\hat{a}$ is wrong.

\begin{proposition}[Answer-Independent Bias Cancellation]
\label{prop:contrastive}
Suppose $r(h_t, c, a) = \beta_{\mathrm{fmt}}(c) + \phi(h_t, a) + \varepsilon(h_t, a)$, where $\beta_{\mathrm{fmt}}(c)$ captures answer-independent closing bias and $\phi(h_t, a)$ measures prefix support for $a$. For any competing $b \ne \hat{a}$ under the same cue $c$,
\begin{align*}
D(h_t, \hat{a}, b) &= r(h_t, c, \hat{a}) - r(h_t, c, b) \\
&= \phi(h_t, \hat{a}) - \phi(h_t, b) + \Delta\varepsilon
\end{align*}
cancels $\beta_{\mathrm{fmt}}(c)$ identically. Dividing by each trace's initial stop-suppression scale $g_0(h)$ yields $D_{\mathrm{norm}} = D(h_t, \hat{a}, b)/g_0(h)$, invariant to positive logit rescalings $\kappa > 0$ above the floor on $g_0(h)$.
\end{proposition}

Figure~\ref{fig:mechanisms}(b) confirms that higher $D_{\mathrm{norm}}$ drives early-stopping loss smoothly to zero across both model families. Next, we derive each component of \textsc{ContraStop} directly from these four results.

\section{From Theory to \textsc{ContraStop}}
\label{sec:method}
\icmlvspace{-0.2em}

Section~\ref{sec:theory} dictates \textsc{ContraStop} in four steps: (1) keep every intermediate token exact ($e{=}0$) and decide only when to stop ($b < 0$, Theorem~\ref{thm:length-response}); (2) estimate $G(h,z) \le \lambda^\star \Delta T(h,z)$ online via a staged contrastive readiness test that cancels closing bias (Proposition~\ref{prop:contrastive}) and controls first-hit loss (Theorem~\ref{thm:first-hit}; Section~\ref{sec:method-readiness}); (3) separate early convergence, mid-chain loops, and heavy-tail congestion into three exit regimes (Section~\ref{sec:method-policy}); and (4) convert saved tokens into multiplicative speedup $S_{\mathrm{cor}}$ via batched probing and dynamic KV admission (Theorem~\ref{thm:factorization}(ii); Section~\ref{sec:method-serving}).

\subsection{Contrastive Stop Readiness}
\label{sec:method-readiness}
\icmlvspace{-0.15em}

Because \texttt{</think>} stays suppressed until the final token (Appendix Figure~\ref{fig:app-cliff}), stopping requires active probing, while Theorem~\ref{thm:first-hit} penalizes early false triggers $\tau$ and Theorem~\ref{thm:factorization}(ii) charges discarded probe tokens to $W_1$. Three progressive stages resolve both constraints:

\paragraph{Stage 1: Per-trace scale calibration.}
During exact decode, we log closing-tag suppression $g_t = \max_{v \ne e} z_v - z_e$ ($e = \texttt{</think>}$) at line/sentence boundaries for free. Setting $g_0 = \max(10, \mathrm{median}(g_{t_1}, \dots, g_{t_5}))$ over the first five post-warmup gaps puts $g_t/g_0$ and contrastive margins on one fixed scale across models (Proposition~\ref{prop:contrastive}).

\paragraph{Stage 2: Immediate-stop pre-filter.}
To avoid running contrastive passes on unfinished chains, a triggered check appends \texttt{\textbackslash n**Final Answer**\textbackslash n\textbackslash boxed} to the live KV cache (stripping any trailing \texttt{Wait} in $O(1)$ time), greedily decodes a trial answer $\hat{a}$, and records its geometric-mean confidence $c_{\mathrm{geo}}$, structural validity (balanced braces, non-empty, no hedging), and immediate stop margin $r_{\mathrm{imm}} = z_e - \max_{v \ne e} z_v$. Outside deep-tail exit, invalid answers or $r_{\mathrm{imm}} \le 0$ discard the probe and restore the KV pointer in $O(1)$ time.

\paragraph{Stage 3: Contrastive answer test.}
Restoring the exact prefix, we score the same closing cue with $\hat{a}$ and with a competing $b_{\mathrm{alt}} \ne \hat{a}$ built from runtime state (second-highest-logit multiple-choice option, prior distinct candidate, or minimal numeric shift; if the closing token ends with a newline, $r_{\mathrm{imm}} = r(h_t, \hat{a})$ directly). By Proposition~\ref{prop:contrastive},
\begin{equation}
D_{\mathrm{norm}}(h_t, \hat{a}, b_{\mathrm{alt}}) = \frac{r(h_t, \hat{a}) - r(h_t, b_{\mathrm{alt}})}{g_0}.
\label{eq:dnorm}
\end{equation}
Prompt-induced closing gives $D_{\mathrm{norm}} \approx 0$, whereas genuine prefix support rejects closing on $b_{\mathrm{alt}}$ and drives $D_{\mathrm{norm}}$ positive ($G \approx 0$; Figure~\ref{fig:mechanisms}(b)).

\ifdefined\isarxiv\else\begin{table*}[t]
\centering
\caption{17-method comparison and $2\times 2$ serving factorial on \texttt{Qwen3-8B} (\texttt{A100-80GB}; $\mathrm{mean} \pm \mathrm{SE}$; Tok includes probes). Efficiency columns \textbf{bold}/\underline{underline} top two within $3$\,pp of Full Dyn-KV; losses $\ge 3$\,pp muted ($>5$\,pp red); blue marks \textsc{ContraStop}.}
\label{tab:main}
\vspace{0.06em}
\scriptsize
\renewcommand{\arraystretch}{0.80}
\setlength{\tabcolsep}{2.2pt}
\resizebox{\textwidth}{!}{%
\begin{tabular}{lcccccccccc}
\toprule
\rowcolor{hdrgray} Method & \multicolumn{5}{c}{\textbf{MATH-500} ($M{=}500$, A100)} & \multicolumn{5}{c}{\textbf{GPQA-Diamond} ($M{=}198$, A100)} \\
\cmidrule(lr){2-6} \cmidrule(lr){7-11}
\rowcolor{hdrgray}  & Acc (\%) $\uparrow$ & Tok (k) $\downarrow$ & Cap (\%) $\downarrow$ & $\mathrm{s/cor}$ $\downarrow$ & $S_{\mathrm{cor}}$ ($\times$) $\uparrow$ & Acc (\%) $\uparrow$ & Tok (k) $\downarrow$ & Cap (\%) $\downarrow$ & $\mathrm{s/cor}$ $\downarrow$ & $S_{\mathrm{cor}}$ ($\times$) $\uparrow$ \\
\midrule
\multicolumn{11}{@{}l}{\textit{Part A: Accuracy-Preserving \& Standard Serving Methods}} \\
Full Thinking (Fixed-$C$) & \underline{95.60}\pmerr{0.92} & 5.24\pmerr{0.18} & 4.40\pmerr{0.92} & 6.15\pmerr{0.25} & 1.00\pmerr{0.00} & 54.04\pmerr{3.55} & 9.80\pmerr{0.32} & 13.64\pmerr{2.44} & 23.38\pmerr{1.97} & 1.00\pmerr{0.00} \\
Full Thinking (Dyn-KV) & \textbf{95.80}\pmerr{0.90} & 5.21\pmerr{0.18} & 4.80\pmerr{0.96} & 3.78\pmerr{0.15} & 1.62\pmerr{0.04} & \underline{60.10}\pmerr{3.49} & 9.50\pmerr{0.32} & 9.60\pmerr{2.10} & \underline{14.52}\pmerr{1.15} & \underline{1.61}\pmerr{0.10} \\
NoWait & \underline{95.60}\pmerr{0.92} & 4.49\pmerr{0.17} & 3.40\pmerr{0.81} & 5.16\pmerr{0.22} & 1.19\pmerr{0.02} & \textbf{63.64}\pmerr{3.43} & \underline{8.06}\pmerr{0.28} & \underline{4.04}\pmerr{1.40} & 15.47\pmerr{1.15} & 1.51\pmerr{0.09} \\
s1 Budget (4K) & 94.00\pmerr{1.06} & 3.67\pmerr{0.07} & \textbf{0.00}\pmerr{0.00} & 3.82\pmerr{0.10} & 1.61\pmerr{0.04} & 56.06\pmerr{3.54} & 5.00\pmerr{0.10} & 0.51\pmerr{0.51} & 9.00\pmerr{0.63} & 2.60\pmerr{0.16} \\
ThinkBrake & 95.20\pmerr{0.96} & 5.21\pmerr{0.18} & 4.40\pmerr{0.92} & 6.19\pmerr{0.25} & 0.99\pmerr{0.01} & 54.04\pmerr{3.55} & 9.87\pmerr{0.32} & 11.62\pmerr{2.28} & 23.78\pmerr{2.00} & 0.98\pmerr{0.04} \\
SyncThink & 95.20\pmerr{0.96} & 5.15\pmerr{0.17} & 3.80\pmerr{0.86} & 6.15\pmerr{0.25} & 1.00\pmerr{0.01} & 56.06\pmerr{3.54} & 9.45\pmerr{0.30} & 7.07\pmerr{1.83} & 21.91\pmerr{1.76} & 1.07\pmerr{0.04} \\
DEER-Qwen3$^*$ & 93.60\pmerr{1.10} & \underline{2.82}\pmerr{0.14} & 1.80\pmerr{0.60} & 3.15\pmerr{0.18} & 1.95\pmerr{0.07} & 57.58\pmerr{3.52} & 8.66\pmerr{0.35} & 12.12\pmerr{2.33} & 19.19\pmerr{1.65} & 1.22\pmerr{0.06} \\
DEER-Qwen3$^*$ (Dyn-KV) & 93.20\pmerr{1.13} & 2.86\pmerr{0.14} & 2.80\pmerr{0.74} & \underline{2.08}\pmerr{0.12} & \underline{2.96}\pmerr{0.11} & 56.57\pmerr{3.53} & \textcolor{black!42}{8.25\pmerr{0.36}} & \textcolor{black!42}{7.07\pmerr{1.83}} & \textcolor{black!42}{12.56\pmerr{1.13}} & \textcolor{black!42}{1.86\pmerr{0.12}} \\
\rowcolor{ourblue} \textsc{ContraStop} (Fixed-$C$) & 95.20\pmerr{0.96} & \textbf{2.79}\pmerr{0.14} & \underline{1.40}\pmerr{0.53} & 3.16\pmerr{0.17} & 1.95\pmerr{0.07} & 57.07\pmerr{3.53} & 7.40\pmerr{0.23} & 1.52\pmerr{0.87} & 15.51\pmerr{1.19} & 1.51\pmerr{0.09} \\
\rowcolor{ourbluedeep} \textbf{\textsc{ContraStop} (Dyn-KV)} & 95.20\pmerr{0.96} & \underline{2.82}\pmerr{0.14} & \underline{1.40}\pmerr{0.53} & \textbf{1.97}\pmerr{0.11} & \textbf{3.12}\pmerr{0.12} & 59.60\pmerr{3.50} & \textbf{7.18}\pmerr{0.23} & \textbf{0.51}\pmerr{0.51} & \textbf{8.95}\pmerr{0.64} & \textbf{2.61}\pmerr{0.18} \\
\midrule
\multicolumn{11}{@{}l}{\textit{Part B: Accuracy-Degraded Baselines Including Tuned Dyn-KV Variants (Efficiency Muted Where Loss $\ge 3$\,pp)}} \\
s1 Budget (2K) & 91.20\pmerr{1.27} & \textcolor{black!42}{2.71\pmerr{0.06}} & \textcolor{black!42}{0.20\pmerr{0.20}} & \textcolor{black!42}{2.88\pmerr{0.09}} & \textcolor{black!42}{2.14\pmerr{0.06}} & 55.05\pmerr{3.54} & 3.42\pmerr{0.12} & 0.51\pmerr{0.51} & 6.29\pmerr{0.48} & 3.72\pmerr{0.27} \\
DTSR-Tag$^*$ & 93.00\pmerr{1.14} & 2.90\pmerr{0.16} & 2.80\pmerr{0.74} & 3.59\pmerr{0.22} & 1.72\pmerr{0.07} & 50.51\pmerr{3.56} & \textcolor{black!42}{1.87\pmerr{0.10}} & \textcolor{black!42}{0.00\pmerr{0.00}} & \textcolor{black!42}{4.09\pmerr{0.38}} & \textcolor{black!42}{5.72\pmerr{0.53}} \\
Random-Matched (Dyn-KV) & \textcolor{red!65!black}{71.60\pmerr{2.02}} & \textcolor{black!42}{1.98\pmerr{0.07}} & \textcolor{black!42}{0.00\pmerr{0.00}} & \textcolor{black!42}{1.48\pmerr{0.06}} & \textcolor{black!42}{4.15\pmerr{0.17}} & \textcolor{red!65!black}{55.05\pmerr{3.54}} & \textcolor{black!42}{5.71\pmerr{0.19}} & \textcolor{black!42}{0.00\pmerr{0.00}} & \textcolor{black!42}{6.79\pmerr{0.51}} & \textcolor{black!42}{3.45\pmerr{0.24}} \\
Dynasor-CoT & \textcolor{red!65!black}{63.40\pmerr{2.16}} & \textcolor{black!42}{0.83\pmerr{0.03}} & \textcolor{black!42}{0.00\pmerr{0.00}} & \textcolor{black!42}{1.23\pmerr{0.06}} & \textcolor{black!42}{5.02\pmerr{0.25}} & \textcolor{red!65!black}{35.35\pmerr{3.41}} & \textcolor{black!42}{0.56\pmerr{0.01}} & \textcolor{black!42}{0.00\pmerr{0.00}} & \textcolor{black!42}{1.27\pmerr{0.13}} & \textcolor{black!42}{18.35\pmerr{1.91}} \\
Dynasor-CoT$^+$ (Dyn-KV) & 92.80\pmerr{1.16} & \textcolor{black!42}{2.98\pmerr{0.07}} & \textcolor{black!42}{0.00\pmerr{0.00}} & \textcolor{black!42}{1.60\pmerr{0.05}} & \textcolor{black!42}{3.83\pmerr{0.11}} & \textcolor{red!65!black}{51.52\pmerr{3.56}} & \textcolor{black!42}{5.64\pmerr{0.31}} & \textcolor{black!42}{4.55\pmerr{1.48}} & \textcolor{black!42}{9.07\pmerr{0.88}} & \textcolor{black!42}{2.58\pmerr{0.20}} \\
SABER-Greedy$^*$ & \textcolor{red!65!black}{56.20\pmerr{2.22}} & \textcolor{black!42}{0.68\pmerr{0.02}} & \textcolor{black!42}{0.00\pmerr{0.00}} & \textcolor{black!42}{1.11\pmerr{0.06}} & \textcolor{black!42}{5.54\pmerr{0.29}} & \textcolor{red!65!black}{35.35\pmerr{3.41}} & \textcolor{black!42}{0.59\pmerr{0.01}} & \textcolor{black!42}{0.00\pmerr{0.00}} & \textcolor{black!42}{1.36\pmerr{0.14}} & \textcolor{black!42}{17.16\pmerr{1.85}} \\
SABER-Strict$^*$ (Dyn-KV) & \textcolor{red!65!black}{89.00\pmerr{1.40}} & \textcolor{black!42}{2.05\pmerr{0.14}} & \textcolor{black!42}{3.00\pmerr{0.76}} & \textcolor{black!42}{1.61\pmerr{0.12}} & \textcolor{black!42}{3.81\pmerr{0.22}} & \textcolor{red!65!black}{45.96\pmerr{3.55}} & \textcolor{black!42}{4.94\pmerr{0.39}} & \textcolor{black!42}{3.03\pmerr{1.22}} & \textcolor{black!42}{10.51\pmerr{1.24}} & \textcolor{black!42}{2.23\pmerr{0.22}} \\
\bottomrule
\end{tabular}%
}
\icmlvspace{-0.55em}
\end{table*}
\fi
\subsection{Three-Regime Online Policy}
\label{sec:method-policy}
\icmlvspace{-0.15em}

To avoid compounding first-hit risk (Theorem~\ref{thm:first-hit}) or probe waste, \textsc{ContraStop} checks only at reflection pivots, in-\texttt{<think>} \texttt{\textbackslash boxed\{\}} completions, or loop checkpoints with geometrically growing spacing. The optimal-stopping rule $G(h,z) \le \lambda^\star \Delta T(h,z)$ holds across three prioritized regimes (\textbf{A $\to$ B $\to$ C}, one fixed threshold set; constants in Appendix~\ref{app:baselines}):
\begin{itemize}[itemsep=0.5pt,topsep=1pt,leftmargin=1.1em]
\item \textbf{Regime A (Early convergence: $G \approx 0$).} When $r_{\mathrm{imm}} > 0$ and both $D_{\mathrm{norm}}$ and $c_{\mathrm{geo}}$ clear their fixed thresholds, the prefix supports $\hat{a}$ with negligible rescue gain left; emitting $\hat{a}$ directly avoids regenerating post-\texttt{</think>} prose.
\item \textbf{Regime B (Repeated looping: $G$ decays mid-chain).} An $O(1)$ CPU tracker monitors rolling four-gram novelty $N_t$; sustained low novelty paired with weakened suppression ($g_t/g_0$) allows exit under a relaxed contrastive bar or three agreeing answers.
\item \textbf{Regime C (Heavy-tail cutoff under KV load: $\lambda^\star \Delta T$ spikes).} Because quadratic KV cost makes long tails lock batch memory and raise $\lambda^\star$, on long stagnant traces (tightened above $65\%$ KV load) dropping the $r_{\mathrm{imm}}$ gate once novelty collapses and modest contrastive or repeated-candidate support holds cuts limit-bound loops early.
\end{itemize}
For code generation, where rolling out functions per probe would inflate $W_1$, \textsc{ContraStop} runs a twelve-token contrastive readiness check inside \texttt{<think>} and decodes the solution once upon stopping.

\subsection{Batched Probing and Dynamic KV Scheduling}
\label{sec:method-serving}
\icmlvspace{-0.15em}

By Theorem~\ref{thm:factorization}(ii), speedup $S_{\mathrm{cor}} = (W_0/W_1)(q_1/q_0)(p_1/p_0)$ requires throughput $q_1$ to scale with freed KV memory (Algorithm~\ref{alg:contrastop}):

\begin{algorithm}[t]
\caption{\textsc{ContraStop} Online Stopping and Serving Loop}
\label{alg:contrastop}
\footnotesize
\begin{algorithmic}[1]
\STATE {\bfseries Input:} Queue $\mathcal{Q}$, paged KV pool $\mathcal{P}$, fixed thresholds.
\WHILE{unfinished queries remain}
  \STATE Admit queued queries up to $C_{\max}$ while~\eqref{eq:kv-admit} holds.
  \STATE Run exact CUDA-graph decode; flush probes every $4$ steps.
  \FOR{each active thinking request $i$ at step $t$}
    \STATE Update boundary scale $g_t, g_0$ and $O(1)$ novelty $N_t$.
    \IF{pivot, \texttt{\textbackslash boxed\{\}}, or Regime~B/C checkpoint}
      \STATE Save $L_{\mathrm{save}}$; probe code or decode $\hat{a}, c_{\mathrm{geo}}, r_{\mathrm{imm}}$.
      \IF{$\hat{a}$ invalid {\bfseries or} ($\neg$Regime~C {\bfseries and} $r_{\mathrm{imm}} \le 0$)}
        \STATE Truncate KV to $L_{\mathrm{save}}$; resume exact decode.
      \ELSE
        \STATE Score $D_{\mathrm{norm}}$~\eqref{eq:dnorm} if needed; test A $\to$ B $\to$ C.
        \STATE If accepted, emit $\hat{a}$ and free KV; else restore $L_{\mathrm{save}}$.
      \ENDIF
    \ENDIF
  \ENDFOR
\ENDWHILE
\end{algorithmic}
\end{algorithm}

\paragraph{Batching pending probes (protecting $q_1$).}
Pending cues buffer for up to four decode steps (or four queued probes) and run in one batched pass, keeping CUDA-graph decoding smooth.

\paragraph{Dynamic KV admission (amplifying $q_1/q_0$).}
Whenever Regimes~A--C free KV pages, waiting requests enter up to $C_{\max}$ once free pages satisfy
\begin{equation}
P_{\mathrm{free}} \ge P_{\mathrm{prompt}} + (|A| + 1)\,P_{\mathrm{grow}}(\bar{L}_A) + P_{\mathrm{probe}},
\label{eq:kv-admit}
\end{equation}
reserving growth headroom $P_{\mathrm{grow}}(\bar{L}_A)$ for active requests $A$ with clean recomputation if KV memory fills up. Full thinking and baselines share this scheduler for clean factorial separation.

\section{Experiments}
\label{sec:experiments}
\icmlvspace{-0.2em}
\ifdefined\isarxiv\fi

We evaluate \textsc{ContraStop} under matched-hardware batched serving using one fixed parameter set calibrated on 128 probe problems ($50$ \textsc{MATH-500}, $48$ \textsc{GPQA-Diamond}, $30$ \textsc{AIME}); \textsc{OlympiadBench}, \textsc{HumanEval}, \texttt{Qwen3-4B}, and \texttt{Qwen3-14B} are disjoint, and Appendix~\ref{app:heldout} verifies matching held-out results.

\begin{figure*}[t]
  \centering
  \includegraphics[width=0.92\textwidth]{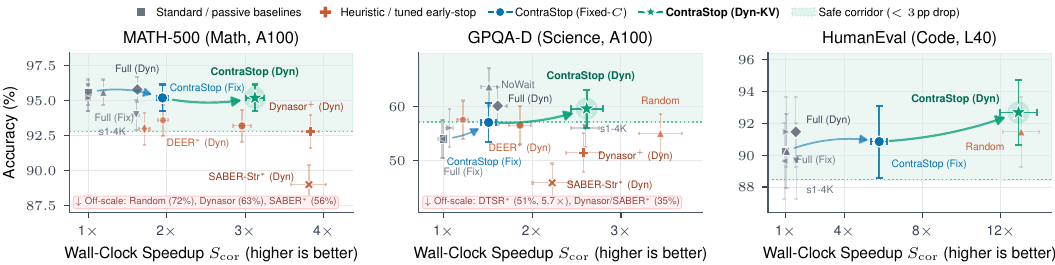}
  \figcapgap{-0.35em}
  \caption{\textbf{Accuracy vs.\ speedup $S_{\mathrm{cor}}$ on \texttt{Qwen3-8B}.} Arrows trace \textsc{Full (Fix)} $\to$ \textsc{ContraStop (Fix)} $\to$ \textsc{ContraStop (Dyn)}; shaded bands mark $<3$\,pp drop vs.\ \textsc{Full (Dyn)} ($\pm 1\text{ SE}$; adaptations marked $^*$).}
  \label{fig:pareto}
  \icmlvspace{-0.35em}
\end{figure*}

\paragraph{Protocol and baselines.}
We evaluate \textsc{MATH-500} ($M{=}500$; \citealp{hendrycks2021math,lightman2024verify}), \textsc{GPQA-Diamond} ($M{=}198$; \citealp{rein2024gpqa}), \textsc{AIME 24/25} ($M{=}60{\times}4$), \textsc{OlympiadBench} ($M{=}674$; \citealp{he2024olympiadbench}), and \textsc{HumanEval} ($M{=}164$; \citealp{chen2021humaneval}) on \texttt{Qwen3-4B/8B/14B}~\citep{yang2025qwen3} and \texttt{DeepSeek-R1-Distill-Llama-8B}~\citep{deepseek2025r1} across \texttt{A100-80GB} and \texttt{L40-48GB} in one \texttt{FlashInfer} engine with matched seeds, limits, and full cost accounting ($W_\pi$ includes discarded probes; $T_\pi$ includes preemptions; problem-clustered and bootstrap SEs in Appendix~\ref{app:results}). Baselines span \textsc{Full (Fixed-$C$/Dyn-KV)}, \textsc{NoWait}, \textsc{s1 Budget}, \textsc{ThinkBrake}, \textsc{SyncThink}, \textsc{Dynasor-CoT}, \textsc{Random-Matched}, and single-engine adaptations$^*$ (\textsc{DEER-Qwen3$^*$}, \textsc{DTSR-Tag$^*$}, \textsc{SABER-Greedy$^*$}, Appendix~\ref{app:baselines}).

\subsection{Main Benchmark Comparison}
\icmlvspace{-0.15em}

Table~\ref{tab:main} and Figure~\ref{fig:pareto} report the 17-method comparison on \texttt{Qwen3-8B} (\texttt{A100-80GB}) and \textsc{HumanEval} (\texttt{L40-48GB}). Whereas sparse attention inflated tokens and truncations (Table~\ref{tab:approx}), \textsc{ContraStop (Dyn-KV)} improves every metric at preserved accuracy: on \textsc{MATH-500}, it nearly halves tokens, cuts truncations threefold, stays within half a point of full accuracy, and exceeds threefold speedup over \textsc{Full (Fixed-$C$)} (nearly twofold over \textsc{Full (Dyn-KV)}); on \textsc{GPQA-Diamond}, it cuts tokens over a quarter, reduces truncations twentyfold to near zero, matches \textsc{Full (Dyn-KV)} within half a point, and exceeds two-and-a-half-fold speedup; on \textsc{HumanEval}, it reaches top pass rate at twelvefold speedup with zero truncations.

The embedded $2\times 2$ factorial in Table~\ref{tab:main} confirms Theorem~\ref{thm:factorization}(ii) (Appendix~\ref{app:factorial}): at fixed concurrency, \textsc{ContraStop} beats \textsc{Full (Fixed-$C$)} and \textsc{DEER-Qwen3$^*$} via token reduction $W_0/W_1$; under memory-bound batching, freed KV blocks multiply that gain by live concurrency ($q_1/q_0$), while long tails still lock KV under \textsc{Full (Dyn-KV)}.

\begin{table*}[t]
\centering
\caption{Transfer across ten math and science suites under one fixed \textsc{ContraStop} threshold set ($\mathrm{mean} \pm \mathrm{SE}$). Per row, \textbf{bold}/\underline{underline} mark top two Acc and $S_{\mathrm{cor}}$, and lower Tok/Cap between Full and \textsc{ContraStop} (blue). HumanEval appears in Fig.~\ref{fig:pareto}(c) and Appendix~\ref{app:results}.}
\label{tab:crossmodel}
\vspace{0.08em}
\scriptsize
\renewcommand{\arraystretch}{0.80}
\setlength{\tabcolsep}{2.0pt}
\resizebox{\textwidth}{!}{%
\begin{tabular}{lllccccccc>{\columncolor{ourblue}}c>{\columncolor{ourblue}}c>{\columncolor{ourblue}}c>{\columncolor{ourblue}}c}
\toprule
\rowcolor{hdrgray}  & & & \multicolumn{3}{c}{Full Thinking (Fixed-$C$)} & \multicolumn{2}{c}{Full (Dyn-KV)} & \multicolumn{2}{c}{DEER-Qwen3$^*$} & \multicolumn{4}{>{\columncolor{ourbluedeep}}c}{\textbf{\textsc{ContraStop} (Dyn-KV)}} \\
\cmidrule(lr){4-6} \cmidrule(lr){7-8} \cmidrule(lr){9-10} \cmidrule(lr){11-14}
\rowcolor{hdrgray} Model & Benchmark & GPU & Acc (\%) $\uparrow$ & Tok (k) $\downarrow$ & Cap (\%) $\downarrow$ & Acc (\%) $\uparrow$ & $S_{\mathrm{cor}}$ ($\times$) $\uparrow$ & Acc (\%) $\uparrow$ & $S_{\mathrm{cor}}$ ($\times$) $\uparrow$ & \multicolumn{1}{>{\columncolor{ourbluedeep}}c}{Acc (\%) $\uparrow$} & \multicolumn{1}{>{\columncolor{ourbluedeep}}c}{Tok (k) $\downarrow$} & \multicolumn{1}{>{\columncolor{ourbluedeep}}c}{Cap (\%) $\downarrow$} & \multicolumn{1}{>{\columncolor{ourbluedeep}}c}{$S_{\mathrm{cor}}$ ($\times$) $\uparrow$} \\
\midrule
\texttt{Qwen3-4B} & MATH-500 & L40 & \underline{95.20}\pmerr{0.96} & \underline{4.96}\pmerr{0.17} & \underline{3.60}\pmerr{0.83} & \textbf{96.00}\pmerr{0.88} & 1.36\pmerr{0.02} & \underline{95.20}\pmerr{0.96} & \underline{1.38}\pmerr{0.04} & 95.00\pmerr{0.98} & \textbf{2.31}\pmerr{0.12} & \textbf{1.00}\pmerr{0.45} & \textbf{3.74}\pmerr{0.13} \\
\texttt{Qwen3-8B} & MATH-500 & A100 & \underline{95.60}\pmerr{0.92} & \underline{5.24}\pmerr{0.18} & \underline{4.40}\pmerr{0.92} & \textbf{95.80}\pmerr{0.90} & 1.62\pmerr{0.04} & 93.60\pmerr{1.10} & \underline{1.95}\pmerr{0.07} & 95.20\pmerr{0.96} & \textbf{2.82}\pmerr{0.14} & \textbf{1.40}\pmerr{0.53} & \textbf{3.12}\pmerr{0.12} \\
\texttt{Qwen3-14B} & MATH-500 & L40 & \underline{96.80}\pmerr{0.79} & \underline{4.58}\pmerr{0.16} & \underline{2.40}\pmerr{0.69} & \textbf{97.00}\pmerr{0.76} & 1.50\pmerr{0.02} & 93.60\pmerr{1.10} & \underline{1.70}\pmerr{0.06} & 96.20\pmerr{0.86} & \textbf{2.17}\pmerr{0.13} & \textbf{1.20}\pmerr{0.49} & \textbf{3.48}\pmerr{0.13} \\
\texttt{DSR1-Llama-8B} & MATH-500 & L40 & \textbf{91.40}\pmerr{1.26} & \underline{3.98}\pmerr{0.17} & \underline{2.60}\pmerr{0.71} & \underline{90.20}\pmerr{1.33} & \underline{1.52}\pmerr{0.06} & 89.20\pmerr{1.39} & 1.23\pmerr{0.05} & 87.40\pmerr{1.49} & \textbf{2.28}\pmerr{0.13} & \textbf{1.20}\pmerr{0.49} & \textbf{2.85}\pmerr{0.14} \\
\texttt{Qwen3-8B} & GPQA-D & A100 & 54.04\pmerr{3.55} & \underline{9.80}\pmerr{0.32} & \underline{13.64}\pmerr{2.44} & \textbf{60.10}\pmerr{3.49} & \underline{1.61}\pmerr{0.10} & 57.58\pmerr{3.52} & 1.22\pmerr{0.06} & \underline{59.60}\pmerr{3.50} & \textbf{7.18}\pmerr{0.23} & \textbf{0.51}\pmerr{0.51} & \textbf{2.61}\pmerr{0.18} \\
\texttt{Qwen3-8B} & GPQA-D & L40 & 55.56\pmerr{3.54} & \underline{9.75}\pmerr{0.31} & \underline{8.59}\pmerr{2.00} & \underline{56.57}\pmerr{3.53} & \underline{1.28}\pmerr{0.07} & 55.56\pmerr{3.54} & 1.09\pmerr{0.06} & \textbf{60.10}\pmerr{3.49} & \textbf{6.97}\pmerr{0.22} & \textbf{1.52}\pmerr{0.87} & \textbf{2.48}\pmerr{0.14} \\
\texttt{DSR1-Llama-8B} & GPQA-D & L40 & 39.39\pmerr{3.48} & \underline{8.81}\pmerr{0.32} & \underline{10.10}\pmerr{2.15} & 41.41\pmerr{3.51} & \underline{1.38}\pmerr{0.14} & \underline{42.93}\pmerr{3.53} & 1.14\pmerr{0.11} & \textbf{43.43}\pmerr{3.53} & \textbf{6.59}\pmerr{0.25} & \textbf{1.01}\pmerr{0.71} & \textbf{2.30}\pmerr{0.24} \\
\texttt{Qwen3-8B} & AIME 24/25 & L40 & \underline{61.67}\pmerr{5.40} & \underline{12.43}\pmerr{0.50} & \underline{40.42}\pmerr{5.35} & \textbf{62.08}\pmerr{5.56} & \underline{1.17}\pmerr{0.04} & 59.17\pmerr{5.38} & 1.14\pmerr{0.06} & 59.58\pmerr{5.51} & \textbf{8.88}\pmerr{0.60} & \textbf{17.50}\pmerr{3.91} & \textbf{1.80}\pmerr{0.10} \\
\texttt{DSR1-Llama-8B} & AIME 24/25 & L40 & 37.92\pmerr{5.02} & \underline{11.47}\pmerr{0.56} & \underline{39.17}\pmerr{4.42} & \textbf{40.42}\pmerr{5.18} & \underline{1.32}\pmerr{0.13} & 37.08\pmerr{4.95} & 1.02\pmerr{0.09} & \underline{38.33}\pmerr{5.02} & \textbf{8.83}\pmerr{0.54} & \textbf{14.58}\pmerr{3.05} & \textbf{1.82}\pmerr{0.18} \\
\texttt{Qwen3-8B} & OlympiadBench & L40 & \textbf{74.33}\pmerr{1.68} & \underline{9.38}\pmerr{0.20} & \underline{24.33}\pmerr{1.65} & \underline{73.44}\pmerr{1.70} & 1.25\pmerr{0.02} & 72.40\pmerr{1.72} & \underline{1.37}\pmerr{0.04} & 71.22\pmerr{1.75} & \textbf{5.87}\pmerr{0.18} & \textbf{6.68}\pmerr{0.96} & \textbf{2.34}\pmerr{0.07} \\
\bottomrule
\end{tabular}%
}
\icmlvspace{-0.20em}
\end{table*}

Competing baselines confirm Section~\ref{sec:theory}. Passive monitors (\textsc{ThinkBrake}, \textsc{SyncThink}) rarely fire before the abrupt final-token jump (Appendix Figure~\ref{fig:app-cliff}). Fixed limits (\textsc{s1}) and \textsc{NoWait} show rigid domain trade-offs, while uncalibrated probes (\textsc{DEER-Qwen3$^*$}, \textsc{DTSR-Tag$^*$}, \textsc{Dynasor-CoT}, \textsc{SABER-Greedy$^*$}) stop eagerly on wrong guesses and lose accuracy online. Even tightened \texttt{Dyn-KV} variants (\textsc{Dynasor-CoT$^+$}, \textsc{SABER-Strict$^*$}) still lose accuracy on \textsc{MATH-500} and drop sharply while running slower on \textsc{GPQA-Diamond} (Appendix~\ref{app:results}). Length-matched \textsc{Random-Matched} collapses on math, confirming convergence detection rather than blind truncation. On \textsc{HumanEval}, every triggered query passes the twelve-token check, cutting decode length over fourfold at top pass rate.

\subsection{Cross-Model and Cross-Hardware Transfer}
\icmlvspace{-0.15em}

Table~\ref{tab:crossmodel} applies the single fixed threshold set without tuning across ten math and science suites on \texttt{Qwen3-4B/8B/14B} and \texttt{DeepSeek-R1-Distill-Llama-8B} across both GPUs. Per-trace $g_0$ normalization cuts tokens and truncations (over twofold on \textsc{AIME 24/25}, nearly fourfold on \textsc{OlympiadBench}) and beats \textsc{Full (Dyn-KV)} and \textsc{DEER-Qwen3$^*$} on every suite, preserving or improving accuracy across all \texttt{Qwen3} scales and \texttt{DeepSeek-R1} \textsc{GPQA-Diamond} and \textsc{AIME}.

Two cases where fixed thresholds fall short emerge: on \textsc{OlympiadBench}, Regime~A stops three-fifths of queries with a slight gain while the modest overall dip reflects one tail threshold on very long chains; on \textsc{DeepSeek-R1}, fixed transfer trades a few points for nearly threefold speed on \textsc{MATH-500}, while heavy overthinking on \textsc{GPQA-Diamond} lets \textsc{Random-Matched} match \textsc{ContraStop} (Appendix~\ref{app:results}). Held-out splits (Appendix~\ref{app:heldout}) match full suites.

\begin{figure*}[t]
  \centering
  \includegraphics[width=0.93\textwidth]{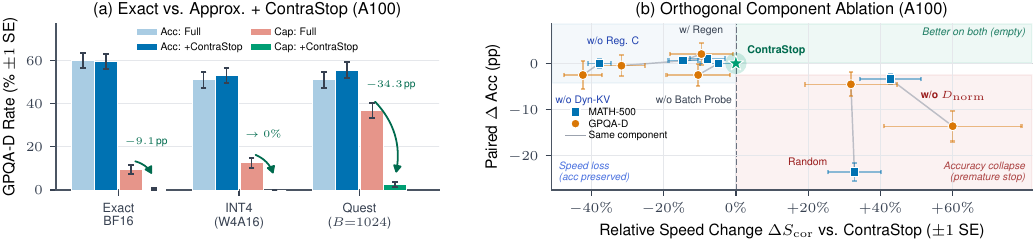}
  \figcapgap{-0.35em}
  \caption{\textbf{Exact vs.\ approximate decoding with \textsc{ContraStop} and ablations.} \textbf{(a)}~Accuracy and truncation drops ($\pm 1\text{ SE}$) on \textsc{GPQA-Diamond} (\texttt{A100-80GB}, Dyn-KV). \textbf{(b)}~Relative speed ($\Delta S_{\mathrm{cor}}$) vs.\ paired $\Delta$ accuracy around \textsc{ContraStop (Dyn-KV)}: speed levers shift left while accuracy guards plunge downward, leaving the top-right empty.}
  \label{fig:cross_ablation}
  \icmlvspace{-0.35em}
\end{figure*}

\begin{table*}[t]
\centering
\caption{Controlled $3\times 2$ comparison (Part~A) and ablations (Part~B) on \texttt{Qwen3-8B} (\texttt{A100-80GB}, Dyn-KV; $\mathrm{mean}\pm\mathrm{SE}$; $S_{\mathrm{cor}}$ vs.\ BF16 Fixed-$C$). Rose marks unchecked approximation; blue marks \textsc{ContraStop}; \textbf{bold}/\underline{underline} mark top two within $3$\,pp of BF16 (Appendix~\ref{app:approx_intervention}).}
\label{tab:ablations}
\vspace{0.08em}
\scriptsize
\renewcommand{\arraystretch}{0.80}
\setlength{\tabcolsep}{2.4pt}
\resizebox{\textwidth}{!}{%
\begin{tabular}{lcccccccc}
\toprule
\rowcolor{hdrgray} Configuration (Single Engine, Dyn-KV) & \multicolumn{4}{c}{\textbf{MATH-500} ($M{=}500$, A100)} & \multicolumn{4}{c}{\textbf{GPQA-Diamond} ($M{=}198$, A100)} \\
\cmidrule(lr){2-5} \cmidrule(lr){6-9}
\rowcolor{hdrgray}  & Acc (\%) $\uparrow$ & Tok (k) $\downarrow$ & Cap (\%) $\downarrow$ & $S_{\mathrm{cor}}$ ($\times$) $\uparrow$ & Acc (\%) $\uparrow$ & Tok (k) $\downarrow$ & Cap (\%) $\downarrow$ & $S_{\mathrm{cor}}$ ($\times$) $\uparrow$ \\
\midrule
\multicolumn{9}{@{}l}{\textit{Part A: Controlled $3\times 2$ Comparison (Exact BF16 vs.\ INT4 Weight Quantization vs.\ Quest Sparse KV)}} \\
Exact BF16 + Full (Dyn-KV) & \textbf{95.80}\pmerr{0.90} & 5.21\pmerr{0.18} & 4.80\pmerr{0.96} & 1.62\pmerr{0.04} & \textbf{60.10}\pmerr{3.49} & \underline{9.50}\pmerr{0.32} & \underline{9.60}\pmerr{2.10} & \underline{1.61}\pmerr{0.10} \\
\rowcolor{ourbluedeep} \textbf{Exact BF16 + \textsc{ContraStop} (Dyn-KV)} & \underline{95.20}\pmerr{0.96} & \underline{2.82}\pmerr{0.14} & \underline{1.40}\pmerr{0.53} & \underline{3.12}\pmerr{0.12} & \underline{59.60}\pmerr{3.50} & \textbf{7.18}\pmerr{0.23} & \textbf{0.51}\pmerr{0.51} & \textbf{2.61}\pmerr{0.18} \\
\rowcolor{failred} INT4 (W4A16) + Full (Dyn-KV) & 94.40\pmerr{1.03} & 5.72\pmerr{0.18} & 7.00\pmerr{1.14} & 0.71\pmerr{0.02} & 51.01\pmerr{3.56} & 9.92\pmerr{0.32} & 12.63\pmerr{2.37} & 0.72\pmerr{0.05} \\
\rowcolor{ourblue} INT4 (W4A16) + \textsc{ContraStop} (Dyn-KV) & 94.00\pmerr{1.06} & 2.85\pmerr{0.15} & 1.60\pmerr{0.56} & 1.45\pmerr{0.05} & 53.03\pmerr{3.56} & 5.96\pmerr{0.21} & 0.00\pmerr{0.00} & 1.43\pmerr{0.11} \\
\rowcolor{failred} Quest ($B{=}1024$) + Full (Dyn-KV) & 92.80\pmerr{1.16} & 5.87\pmerr{0.21} & 9.80\pmerr{1.33} & 1.98\pmerr{0.05} & 51.01\pmerr{3.56} & 11.22\pmerr{0.37} & 36.87\pmerr{3.44} & 1.82\pmerr{0.12} \\
\rowcolor{ourblue} Quest ($B{=}1024$) + \textsc{ContraStop} (Dyn-KV) & 94.20\pmerr{1.05} & \textbf{2.69}\pmerr{0.12} & \textbf{1.20}\pmerr{0.49} & \textbf{4.06}\pmerr{0.14} & 55.56\pmerr{3.54} & 7.21\pmerr{0.24} & 2.53\pmerr{1.12} & 3.31\pmerr{0.24} \\
\midrule
\multicolumn{9}{@{}l}{\textit{Part B: Single-Variable Component Ablations of Exact BF16 + \textsc{ContraStop} (Dyn-KV)}} \\
w/o Contrastive $D_{\mathrm{norm}}$ & 91.80\pmerr{1.23} & 1.85\pmerr{0.11} & 0.60\pmerr{0.35} & 4.46\pmerr{0.20} & 45.96\pmerr{3.55} & 3.22\pmerr{0.27} & 0.00\pmerr{0.00} & 4.18\pmerr{0.41} \\
w/o $r_{\mathrm{imm}}$ Pre-filter & 95.60\pmerr{0.92} & 2.84\pmerr{0.14} & \textbf{1.40}\pmerr{0.53} & \underline{3.10}\pmerr{0.11} & \underline{59.60}\pmerr{3.50} & \textbf{7.13}\pmerr{0.23} & \underline{1.52}\pmerr{0.87} & \underline{2.53}\pmerr{0.16} \\
w/o Heavy-Tail Cutoff (Reg. C) & \textbf{96.20}\pmerr{0.86} & 2.95\pmerr{0.15} & 2.20\pmerr{0.66} & 2.88\pmerr{0.11} & 59.09\pmerr{3.50} & 8.81\pmerr{0.30} & 6.06\pmerr{1.70} & 1.79\pmerr{0.12} \\
w/o Batched Probing & 95.20\pmerr{0.96} & \textbf{2.81}\pmerr{0.14} & \underline{1.60}\pmerr{0.56} & 2.97\pmerr{0.11} & 57.07\pmerr{3.53} & \underline{7.18}\pmerr{0.23} & \underline{1.52}\pmerr{0.87} & 2.34\pmerr{0.16} \\
w/ Post-\texttt{</think>} Regen & \underline{95.80}\pmerr{0.90} & 3.34\pmerr{0.14} & \underline{1.60}\pmerr{0.56} & 2.67\pmerr{0.08} & \textbf{61.62}\pmerr{3.46} & 7.67\pmerr{0.23} & \underline{1.52}\pmerr{0.87} & 2.36\pmerr{0.16} \\
\bottomrule
\end{tabular}%
}
\icmlvspace{-0.20em}
\end{table*}

\subsection{Ablations}
\icmlvspace{-0.15em}

Table~\ref{tab:ablations}~(Part~B) and Figure~\ref{fig:cross_ablation}(b) isolate each component on \texttt{Qwen3-8B} (\texttt{A100-80GB}; full table in Appendix~\ref{app:results}):
\begin{itemize}[itemsep=0pt,topsep=0.5pt,leftmargin=1.1em]
\item \textbf{Contrastive margin ($D_{\mathrm{norm}}$).} Removing the competing-answer swap causes the largest drop on both suites, confirming Proposition~\ref{prop:contrastive}: prompt bias accepts wrong guesses.
\item \textbf{Immediate-stop pre-filter ($r_{\mathrm{imm}}$).} Dropping the post-brace filter keeps accuracy via $D_{\mathrm{norm}}$ but increases discarded probes and truncations on \textsc{GPQA-Diamond}.
\item \textbf{Heavy-tail cutoff (Regime~C).} Disabling Regime~C multiplies truncations twelvefold on \textsc{GPQA-Diamond} and lowers speed (Regime~B in Appendix~\ref{app:results}).
\item \textbf{Batched probing and answer reuse.} Unbatched probing fragments CUDA-graph decode; regenerating post-\texttt{</think>} prose wastes tokens and slows decode.
\end{itemize}
Figure~\ref{fig:cross_ablation}(b) shows clean separation: accuracy guards ($D_{\mathrm{norm}}$) prevent downward collapse, while speed levers prevent leftward slowdown.

\section{Discussion: Broader Connections}
\label{sec:discussion}
\icmlvspace{-0.2em}

\paragraph{Unifying approximation failures across paradigms.}
Sparse attention, quantization, MoE pruning, and relaxed speculation share Theorem~\ref{thm:length-response}'s $(1-eb)^{-1}$ bottleneck. Table~\ref{tab:ablations}~(Part~A) and Figure~\ref{fig:cross_ablation}(a) verify this in one \texttt{FlashInfer} Dyn-KV engine across Exact BF16, \texttt{torchao} INT4, and \textsc{Quest} ($B{=}1024$) on \textsc{MATH-500} and \textsc{GPQA-Diamond} (Appendix~\ref{app:approx_intervention}). Both approximations inflate tokens, multiply truncations, and lose accuracy. Adding \textsc{ContraStop} fixes length inflation ($b$), cuts truncations near zero, rescues \textsc{GPQA-Diamond} accuracy, and roughly doubles speed, yet both still trail Exact BF16 + \textsc{ContraStop} due to step error ($a > 0$). Exact decode ($e{=}0$) with \textsc{ContraStop} thus dominates accuracy-preserving serving while composing cleanly with recent KV-memory architectures acting on orthogonal axes of Theorem~\ref{thm:factorization}(ii): cross-layer KV sharing (\textsc{LastKV},~\citealp{cai2026lastkv}) compresses historical cache along network depth via continued training, while bounded GPU working sets with host-archived exact-KV recall (\textsc{QCC},~\citealp{marchematics2026qcc}) preserve exact retrieval within fixed GPU memory. Because both improve per-token KV efficiency ($q_1/q_0$) without shortening redundant reasoning tails ($W_0/W_1$), pairing them with \textsc{ContraStop} combines both multipliers while protecting reasoning accuracy.\ifdefined\isarxiv\ This trajectory-level view also complements structural analyses of when attention maps are intrinsically compressible~\citep{yang2026beyondsparseweights,deng2025naturallysparseattention}, how KV rounding noise behaves across value channels~\citep{li2027valuechannels}, and what cross-layer key--value sharing costs~\citep{li2027readdepth}.\fi

\paragraph{Why reflection words decouple from convergence.}
Overthinking~\citep{chen2025overthinking,yeo2025demystifying} and fragile self-correction~\citep{huang2024selfcorrect} share one root cause: inside \texttt{<think>}, convergence decouples from surface reflection words. Natural \texttt{</think>} logits jump only on the final token (Appendix Figure~\ref{fig:app-cliff}), while \texttt{Wait} fires in both recovery and loops; blind suppression (\textsc{NoWait}) cuts recovery, whereas $D_{\mathrm{norm}}$ tests whether the prefix resists a competing answer.\ifdefined\isarxiv\ This mirrors broader findings on how LLMs default to canonical completions under constraint~\citep{shi2026canonicaljump}, why formal mathematical generation can emit abundant auxiliary steps~\citep{li2026floodharvest}, and how contrastive tests isolate genuine identification from superficial matching~\citep{li2026contrastivegen}.\fi

\paragraph{From token counts to KV-bounded scaling.}
Test-time scaling laws typically plot accuracy against raw tokens~\citep{snell2025scaling}. Under batched serving, Theorem~\ref{thm:factorization} shows tail trimming yields super-linear wall-clock gains because long chains lock KV blocks across the batch, especially under parallel search or shared-KV best-of-$N$; practical scaling should track seconds per correct answer rather than tokens alone.\ifdefined\isarxiv\ Incorporating memory constraints into scaling analyses~\citep{yang2026onespectrum} and pairing adaptive stopping with anytime-valid post-selection certificates~\citep{li2026anytimepacbayes,li2026recalibratingmanyquestions} offers a natural next step toward certified KV-bounded serving.\fi

\section{Related Work}
\label{sec:related}
\icmlvspace{-0.2em}

\paragraph{Approximate inference and length inflation.}
Accelerators speed up single steps via sparse attention or KV compression~\citep{tang2024quest,sun2026resa,guan2026sparserepairer,cai2026lastkv,marchematics2026qcc}, quantization~\citep{liu2024kivi,lian2026quantizationinflates}, MoE pruning~\citep{zeng2026fewerexperts}, or speculative decoding~\citep{leviathan2023speculative,wang2026acceptance} (full survey in Appendix~\ref{app:related}). Aggressive approximation lengthens chains across all four families; Theorem~\ref{thm:length-response} unifies them and motivates exact decode with stopping control.\ifdefined\isarxiv\ Complementary theoretical and systems studies further analyze long-context attention compression~\citep{xiong2025parallelcomp,yang2026beyondsparseweights,li2026smoothnessrecall} and low-bit weight or KV-cache quantization~\citep{li2027valuechannels,daliri2025onebitscaling}.\fi

\paragraph{Adaptive stopping and batched serving.}
Training-free stopping uses token limits~\citep{muennighoff2025s1}, pivot suppression~\citep{wang2025nowait}, natural stop logits~\citep{song2026thinkbrake,li2026syncthink}, or inside-\texttt{<think>} probes~\citep{fu2025dynasor,yang2026deer,xiang2026dtsr,cheng2026saber}. Orthogonal work trains concise models via RL~\citep{luo2026o1pruner,aggarwal2025l1} or improves continuous batching~\citep{yu2022orca,kwon2023vllm,ye2025flashinfer}. \textsc{ContraStop} joins optimal stopping~\citep{wald1945sequential,chow1971great} with contrastive bias cancellation and dynamic KV batching.\ifdefined\isarxiv\ Related efforts examine what pretraining makes learnable from rewards~\citep{yang2026learningfromrewards}, cascade routing for cost-effective code repair~\citep{zhang2026aprrouter}, and anytime-valid certification and transferable evaluation for adaptive inference~\citep{li2026anytimepacbayes,long2027evaluationcoresets}.\fi

\section{Conclusion}
\label{sec:conclusion}
\icmlvspace{-0.20em}

Accelerating single steps via approximate inference often backfires on hard reasoning, compounding errors into longer chains, extra truncations, and slower correct answers. Our length-response law isolates this ceiling and derives \textsc{ContraStop}: keep intermediate decoding exact, filter closing bias with a competing answer, and reinvest freed KV memory into larger batches for multi-fold speedups across five benchmarks, four models, and two GPUs.

\section*{Limitations}
We evaluate single-trajectory serving on open-weight reasoning models that expose explicit \texttt{<think>} delimiters (\texttt{Qwen3-4B/8B/14B} and \texttt{DeepSeek-R1-Distill-Llama-8B}) under single-run wall-clock timings on \texttt{A100-80GB} and \texttt{L40-48GB} GPUs. Although our fixed threshold set transfers without per-benchmark tuning across ten math and science suites and a code benchmark, extreme trace lengths (such as \textsc{OlympiadBench}) or distinct post-training styles (such as \texttt{DeepSeek-R1} on \textsc{MATH-500}) exhibit a small accuracy--speed trade-off under one global cutoff. Extending exact-decode early stopping and dynamic KV batching to multi-trajectory tree search, multi-turn tool-use loops, reasoning models without explicit delimiter tags, and disaggregated prefill--decode serving remains an important direction for future work.

\FloatBarrier
\bibliographystyle{plainnat}
\bibliography{refs}

\clearpage
\appendix
\let\addcontentsline\origaddcontentsline
\startcontents[appendix]
\begin{center}
{\Large\bfseries Appendix}
\end{center}
\vspace{0.3em}
\printcontents[appendix]{l}{1}{\setcounter{tocdepth}{2}}
\vspace{0.8em}
\hrule
\vspace{0.8em}

\begin{figure}[htbp]
  \centering
  \includegraphics[width=0.68\textwidth]{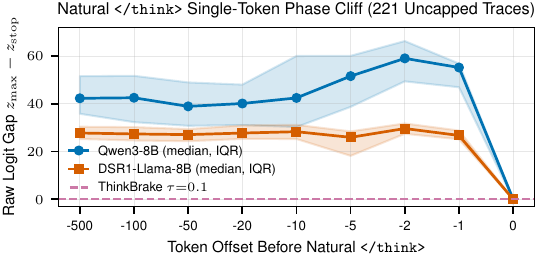}
  \caption{\textbf{Natural \texttt{</think>} single-token phase cliff across 221 uncapped traces.} Median raw stop suppression $z_{\max} - z_{\mathrm{stop}}$ with interquartile shaded band versus token offset prior to natural termination on \texttt{Qwen3-8B} and \texttt{DeepSeek-R1-Distill-Llama-8B}. Suppression stays flat ($55.2$ and $26.7$ logit gap at offset $-1$) until collapsing on token $0$, preventing passive threshold monitors (\textsc{ThinkBrake}, \textsc{SyncThink}) from firing early.}
  \label{fig:app-cliff}
\end{figure}

\paragraph{Reader Roadmap.}
This appendix provides extended literature discussion, complete mathematical proofs, baseline and sparse-attention protocols, and complete per-suite empirical results supporting all claims in the main paper:
\begin{itemize}
\item \textbf{Appendix~\ref{app:related}} synthesizes extended concurrent work on per-token approximation length inflation, uncertainty-driven stopping, routing, CUDA-graph serving, and reasoning benchmarks.
\item \textbf{Appendix~\ref{app:proofs}} presents complete proofs of Theorems~\ref{thm:length-response}--\ref{thm:first-hit}, Corollary~\ref{cor:crossover}, and Proposition~\ref{prop:contrastive}.
\item \textbf{Appendix~\ref{app:baselines}} documents exact prompt formats, the natural \texttt{</think>} single-token cliff (Figure~\ref{fig:app-cliff}), sparse-attention and stopping baseline specifications (including single-engine adaptations \textsc{DEER-Qwen3}$^*$, \textsc{SABER-Greedy}$^*$, and \textsc{DTSR-Tag}$^*$), frozen \textsc{ContraStop} hyperparameters, and statistical inference methodology.
\item \textbf{Appendix~\ref{app:results}} reports complete per-benchmark tables across all eleven early-stopping suites, the exact $2\times 2$ factorial decomposition (Appendix~\ref{app:factorial}), the strictly held-out disjoint complement excluding all 128 calibration problems (Appendix~\ref{app:heldout}), the complete five-suite per-token sparse-attention audit (Appendix~\ref{app:sparse}), and the single-engine $3\times 2$ INT4 and \textsc{Quest} causal intervention audit (Appendix~\ref{app:approx_intervention}).
\end{itemize}

\section{Extended Related Work}
\label{app:related}

To keep the main text readable and concise, we synthesize here the full literature landscape surrounding per-token approximate inference, adaptive reasoning stopping, classical optimal stopping, calibration, batched LLM serving, and theoretical foundations of modern Transformers.

\paragraph{Per-token approximate inference, KV-cache compression, and length inflation.}
A large literature accelerates individual decoding steps via sparse KV attention, cross-layer KV sharing, and bounded GPU working sets with host-archived exact recall~\citep{zhang2023h2o,xiao2024streamingllm,liu2023scissorhands,li2024snapkv,tang2024quest,cai2025pyramidkv,cai2025rkv,xiao2024infllm,xiao2025duoattention,jiang2024minference,yang2025tidaldecode,chen2025magicpig,yuan2025nsa,lu2025moba,gao2025seerattention,gao2026seerattentionr,sun2026resa,guan2026sparserepairer,song2026jssa,li2026breadthkv,cai2026abridgekv,tian2026skipkv,ramachandran2026thinkv,adnan2024keyformer,xiong2025parallelcomp,li2026smoothnessrecall,cai2026lastkv,marchematics2026qcc}. Complementary theoretical work characterizes when attention maps are genuinely compressible~\citep{yang2026beyondsparseweights,deng2025naturallysparseattention,addanki2023streamingattention,liang2025infiniteprefix}, what cross-layer key--value sharing costs~\citep{li2027readdepth}, how kernel and spectral bottlenecks constrain attention generalization~\citep{ke2025curseofattention}, and how sparsely activated networks behave statistically~\citep{li2026sparseactivated}. Parallel lines pursue low-bit KV and weight quantization~\citep{liu2024kivi,lian2026quantizationinflates,bao2026ratio,shi2026concisequant,choi2026rtaq,lin2026fisherquant,li2026mixedprecision,li2027valuechannels,daliri2025onebitscaling}, mixture-of-experts pruning~\citep{zeng2026fewerexperts}, and speculative decoding~\citep{leviathan2023speculative,chen2023speculative,cai2024medusa,li2024eagle,li2024eagle2,li2025eagle3,sun2024triforce,sadhukhan2025magicdec,fu2024lookahead,zhang2024selfspec,urban2026adaptivespec,wang2026acceptance}. Across these paradigms, recent empirical audits independently observed that aggressive per-step approximation lengthens reasoning chains and degrades accuracy~\citep{gao2026seerattentionr,guan2026sparserepairer,cai2026abridgekv,lian2026quantizationinflates,zeng2026fewerexperts,wang2026acceptance}. Theorem~\ref{thm:length-response} unifies these disparate phenomena into a single autoregressive length-response and crossover law.

\paragraph{Reasoning models, overthinking, language generation, and adaptive stopping.}
Long chain-of-thought reasoning models~\citep{wei2022cot,shao2024deepseekmath,deepseek2025r1,yang2025qwen3,abdin2025phi4,openai2024o1,openai2025o3} frequently suffer from both overthinking~\citep{chen2025overthinking,yeo2025demystifying} and underthinking~\citep{wang2025underthinking}, alongside well-documented limits to intrinsic self-correction~\citep{huang2024selfcorrect,kamoi2024selfcorrection} and failure to depart from canonical default completions when problem constraints require non-default jumps~\citep{shi2026canonicaljump}. Theoretical analyses of language generation in the limit further show why producing valid mathematical discoveries can require extensive intermediate output~\citep{li2026floodharvest}, characterize finite witnesses and separation-width hierarchies for generation~\citep{li2026charlanggen}, and analyze contrastive identification mechanisms~\citep{li2026contrastivegen}. Training-free controls apply fixed token caps~\citep{muennighoff2025s1,han2025tokenbudget}, suppress reflection pivots~\citep{wang2025nowait}, skip thinking entirely~\citep{ma2025nothinking}, or prune intermediate steps~\citep{li2025thinkless}. Adaptive stopping methods monitor repeated trial agreement (\textsc{Dynasor-CoT},~\citealp{fu2025dynasor}), inside-\texttt{<think>} answer confidence (\textsc{DEER},~\citealp{yang2026deer}), sufficiency tags (\textsc{DTSR},~\citealp{xiang2026dtsr}), confidence trajectories (\textsc{TRACE},~\citealp{li2026trace}), adversarial branch consistency (\textsc{SABER},~\citealp{cheng2026saber}), entropy and selective risk (\textsc{DoubtLess},~\citealp{luo2026doubtless}; \textsc{ASAG},~\citealp{li2026asag}; \textsc{CALM},~\citealp{liu2026calm};~\citealp{dong2026earlyexit,sharma2025thinkjustenough,fu2026deepconf}), or natural stop-token logits (\textsc{ThinkBrake},~\citealp{song2026thinkbrake}; \textsc{SyncThink},~\citealp{li2026syncthink}), while recent audits highlight latent reasoning and hidden probe overhead~\citep{koh2026spurious,nguyen2026audit,chu2026flcva}. Complementary training-based and routing approaches include RL length regularization and reward-learnability analyses~\citep{luo2026o1pruner,aggarwal2025l1,fang2025thinkless,fan2026thinkbudget,yang2026learningfromrewards}, concise prompting~\citep{renze2024ccot,xu2025cod}, speculative thinking~\citep{yang2025speculativethinking,pan2025specreason}, dynamic routing and cascade cost control~\citep{ong2025routellm,chen2023frugalgpt,maheswaran2025arbitrage,liu2026raps,liu2025thoughtmani,zhang2026cobir,li2026babr,li2026circuit,zhang2026aprrouter}, and multi-sample test-time search~\citep{wang2023selfconsistency,yao2023tree,lightman2024verify,aggarwal2023adaptiveconsistency,li2024esc,agarwal2025ffs,brown2024monkeys,snell2025scaling}.

\paragraph{Optimal stopping, calibration, batched serving, and evaluation.}
Our mathematical formulation connects adaptive reasoning termination to classical sequential analysis, optimal stopping, renewal-reward theory, and stochastic timing laws~\citep{wald1945sequential,wald1947sequential,chow1971great,peskir2006stopping,shiryaev2007optimal,bellman1952dp,puterman1994mdp,bertsekas2017dp,howard1966informationvalue,blackwell1953experiments,vlasiou2014renewalreward,ross2019probability,li2026singularitydistribution}, adaptive computation and early-exit networks~\citep{graves2016act,banino2021pondernet,teerapittayanon2016branchynet,xin2020deebert,schuster2022calm}, and selective calibration, anytime-valid test-time certification, and heavy-tail bounds~\citep{guo2017calibration,geifman2017selective,angelopoulos2023conformal,kadavath2022know,kuhn2023semantic,bachmann2025judge,sun2026judi,li2026anytimepacbayes,li2026contextoverfitting,li2026recalibratingmanyquestions,long2027evaluationcoresets,li2026boundedkurtosis}. On the systems side, our KV-headroom serving analysis builds directly on continuous batching, FlashAttention, FlashInfer, grouped-query attention, CUDA-graph capture, and disaggregated serving~\citep{vaswani2017attention,shazeer2019mqa,ainslie2023gqa,su2024rope,tillet2019triton,williams2009roofline,wolff1989queues,yu2022orca,kwon2023vllm,dao2022flashattention,dao2024flashattention2,shah2024flashattention3,ye2025flashinfer,agrawal2023chunked,agrawal2024sarathi,zhong2024distserve,patel2024splitwise,zheng2024sglang,sheng2023flexgen,liu2026foundry,ghosh2025pygraph,yadav2026jit}. Finally, evaluating across progressively harder mathematical, scientific, and coding benchmarks~\citep{cobbe2021gsm8k,austin2021mbpp,hendrycks2021math,chen2021humaneval,rein2024gpqa,he2024olympiadbench,gao2025omni,balunovic2025matharena,jain2025livecodebench} with matched controlled audits, cluster bootstrap, and multiple-comparison control~\citep{efron1994bootstrap,holm1979sequential,li2027hypergraphlift} ensures that efficiency gains hold beyond saturated short-trace regimes.

\paragraph{Transformer scaling, adaptation, optimization, and trustworthy foundations.}
Our focus on training-free inference-time serving complements broader theoretical studies of Transformer scaling and memory-data tradeoffs~\citep{yang2025transformerscaling,yang2026onespectrum}, architectural signal geometry and representation superposition~\citep{li2026birkhoffgeometry,shi2026superposition}, parameter-efficient and in-context adaptation~\citep{li2026categoricalatlas,chu2023unbiasedincontextlearning}, optimization acceleration and adaptive scheduling~\citep{deng2024enhancingsgd,song2023learningrateschedule}, approximation--efficiency tradeoffs in generative flow models~\citep{cao2025videolatentflow,long2025timeseriesgeneration}, and privacy, data recovery, and copyright protection in Transformer weights and attention maps~\citep{chu2024copyrightregression,deng2023unmaskingtransformers,li2023gradientleakage}.

\section{Complete Mathematical Proofs}
\label{app:proofs}

\subsection{Proof of Theorem~\ref{thm:length-response} (Autoregressive Length-Response Law)}
\begin{proof}
Fix a problem and trained model on a common finite prefix tree of maximum horizon $H$, where each leaf $c$ carries length $L(c)$ and terminal error $r(c) \in [0,1]$. For any leaf functional $Y$, let $V_Y(h) = \mathbb{E}_{\pi_0}[Y \mid h]$ be the counterfactual expected value obtained by continuing from prefix $h$ under the unmodified policy $\pi_0$, with $V_Y(c) = Y(c)$ on every leaf $c$. At every internal prefix $h$, the Bellman recursion gives $V_Y(h) = \langle \pi_0(\cdot \mid h), V_Y(h\cdot) \rangle$. Therefore, along any trajectory drawn from $\pi_x$, taking one step under $\pi_x$ changes $V_Y$ in conditional expectation by
\[
\mathbb{E}_{v \sim \pi_x(\cdot \mid h)}\!\left[V_Y(hv) - V_Y(h)\right]
= \langle \pi_x(\cdot \mid h) - \pi_0(\cdot \mid h),\, V_Y(h\cdot) \rangle.
\]
Summing this telescoping martingale difference over all visited internal prefixes weighted by visit probability $\nu_x(h)$ cancels all interior nodes and leaves exactly the difference between leaf expectation under $\pi_x$ and root expectation under $\pi_0$:
\[
\mathbb{E}_{\pi_x}[Y] - \mathbb{E}_{\pi_0}[Y]
= \sum_h \nu_x(h)\,\langle \pi_x(\cdot \mid h) - \pi_0(\cdot \mid h),\, V_Y(h\cdot) \rangle.
\]
Taking $Y = L$ and $Y = r$, and substituting $B(x) = m_x e$ together with the definitions of $b$ and $a$, yields
\[
m_x - m_0 = B(x)\, b = m_x e b,
\qquad
R_x - R_0 = B(x)\, a = m_x e a.
\]
Since $m_x, m_0 > 0$, rearranging the first identity gives $1 - e b = m_0 / m_x > 0$ and hence
\[
m_x = \frac{m_0}{1 - eb},
\qquad
R_x - R_0 = \frac{m_0 e a}{1 - eb}.
\]
With unmodified per-step decode time normalized to $1$ and approximate per-step decode time $1/s$ under matched prefill, the decode time ratio is $T_x / T_0 = (m_x / s) / m_0 = 1 / [s(1 - eb)]$. Thus $T_x < T_0$ holds if and only if $s(1 - eb) > 1$, i.e., $eb < 1 - 1/s$, and $R_x - R_0 \le \delta$ holds if and only if $m_0 e a \le \delta(1 - eb)$. Conversely, whenever $eb > 1 - 1/s$ and $a > 0$, both $T_x > T_0$ and $R_x > R_0$ hold simultaneously (the double-inferior regime).
\end{proof}

\subsection{Proof of Corollary~\ref{cor:crossover} (Two-Sided Crossover Under Smooth Perturbation)}
\begin{proof}
Let $\ell_x(c) = \log(\mathsf{Q}_x(c)/\mathsf{P}_0(c))$ be the trajectory log-likelihood ratio on the finite prefix tree, with score $S = \ell'_0$, curvature $V = -\ell''_0$, and $K = S^2 - V$. Differentiating $\mathbb{E}_x[Y] = \mathbb{E}_0[Y \exp(\ell_x)]$ twice at $x = 0$ on the finite tree gives
\[
\left.\frac{\mathrm{d}}{\mathrm{d}x}\mathbb{E}_x[Y]\right|_{x=0} = \mathbb{E}_0[Y S] = \mathrm{Cov}_0(Y, S),
\qquad
\left.\frac{\mathrm{d}^2}{\mathrm{d}x^2}\mathbb{E}_x[Y]\right|_{x=0} = \mathbb{E}_0[Y K] = \mathrm{Cov}_0(Y, K),
\]
using $\mathbb{E}_0[S] = \mathbb{E}_0[K] = 0$ (from $Y \equiv 1$). Setting $Y_T = L / m_0$ and $Y_R = r$ yields $F_j(0) = 0$, $F'_j(0) = -A_j$, and $F''_j(0) = 2 C_j$ with explicit trajectory score-covariance constants $A_T = s'(0) - \mathrm{Cov}_0(L/m_0, S)$, $A_R = -\mathrm{Cov}_0(r, S)$, $C_T = \tfrac{1}{2}[\mathrm{Cov}_0(L/m_0, K) - s''(0)]$, and $C_R = \tfrac{1}{2}\mathrm{Cov}_0(r, K)$. The regularity conditions on $[0, X]$ are $A_j > 0$, $C_j > 0$, $|F'''_j| \le M_j$, $M_j X < 3 C_j$, and $C_j X - M_j X^2/6 > A_j$ for $j \in \{T, R\}$.

Define the reduced function $G_j(x) = F_j(x)/x$ for $x \in (0, X]$ with continuous extension $G_j(0) = -A_j$. By Taylor's theorem with Lagrange remainder under $|F'''_j| \le M_j$ on $[0, X]$,
\[
-A_j + C_j x - \frac{M_j x^2}{6} \le G_j(x) \le -A_j + C_j x + \frac{M_j x^2}{6}.
\]
Because $G_j(x) = \int_0^1 F'_j(vx)\,\mathrm{d}v$, differentiating under the integral gives
\[
G'_j(x) = \int_0^1 v\, F''_j(vx)\,\mathrm{d}v \ge \int_0^1 v(2 C_j - M_j v x)\,\mathrm{d}v = C_j - \frac{M_j x}{3} > 0
\]
for every $x \in (0, X]$ by the condition $M_j X < 3 C_j$. Since $G_j(0) = -A_j < 0$ and $G_j(X) \ge -A_j + C_j X - M_j X^2/6 > 0$, strict monotonicity guarantees a unique positive root $x_j \in (0, X)$. The unique positive roots of the upper and lower quadratic envelopes bracket $x_j$ from below and above, simplifying directly to
\[
\frac{2 A_j}{C_j + \sqrt{C_j^2 + \tfrac{2}{3}M_j A_j}}
\;\le\; x_j \;\le\;
\frac{2 A_j}{C_j + \sqrt{C_j^2 - \tfrac{2}{3}M_j A_j}}.
\]
Note that the discriminant $C_j^2 - \tfrac{2}{3}M_j A_j$ is strictly positive because $C_j X - M_j X^2/6 > A_j$ implies $M_j A_j < M_j X(C_j - M_j X/6) < \tfrac{3}{2} C_j^2$ under $M_j X < 3 C_j$. Since $F_j$ has the same sign as $G_j$ on $(0, X]$, $F_T, F_R < 0$ for $0 < x < \min(x_T, x_R)$ and $F_T, F_R > 0$ for $\max(x_T, x_R) < x \le X$.
\end{proof}

\subsection{Proof of Theorem~\ref{thm:factorization} (Exact-Prefix Stopping and Serving Factorization)}
\begin{proof}
\textbf{(i) Rescue--damage criterion.} Conditioned on prefix $h$ and serving state $z$, the expected objective advantage of continuing over stopping immediately is
\[
\Delta J(h, z)
= \mathbb{E}[Y_c - \lambda T_c \mid h, z] - \mathbb{E}[Y_s - \lambda T_s \mid h, z]
= \mathbb{E}[Y_c - Y_s \mid h, z] - \lambda\,\mathbb{E}[T_c - T_s \mid h, z].
\]
Since $Y_s, Y_c \in \{0,1\}$, $Y_c - Y_s$ equals $+1$ on $\{Y_s{=}0, Y_c{=}1\}$, $-1$ on $\{Y_s{=}1, Y_c{=}0\}$, and $0$ otherwise, giving $\mathbb{E}[Y_c - Y_s \mid h, z] = G(h, z)$ and $\Delta J(h, z) \le 0 \iff G(h, z) \le \lambda\,\Delta T(h, z)$. For the shadow price, write $\mathrm{s/cor}(\pi) = \bar{T}_\pi / p_\pi$ with mean per-query time $\bar{T}_\pi = T_\pi / N$. Under negligible cross-query spillovers, perturbing $\pi^\star$ on a prefix set of probability $\epsilon$ shifts accuracy by $\epsilon \Delta p$ and per-query time by $\epsilon \Delta \bar{T}$. Differentiating $\mathrm{s/cor}(\epsilon) = (\bar{T}_{\pi^\star} + \epsilon \Delta \bar{T})/(p_{\pi^\star} + \epsilon \Delta p)$ at $\epsilon = 0$ yields
\[
\left.\frac{\mathrm{d}}{\mathrm{d}\epsilon}\mathrm{s/cor}(\epsilon)\right|_{\epsilon=0}
= \frac{\bar{T}_{\pi^\star}}{p_{\pi^\star}^2}\left(\frac{p_{\pi^\star}}{\bar{T}_{\pi^\star}}\Delta \bar{T} - \Delta p\right).
\]
Thus a perturbation strictly reduces $\mathrm{s/cor}$ iff $\Delta p > (p_{\pi^\star}/\bar{T}_{\pi^\star})\Delta \bar{T}$, identifying $\lambda^\star = p_{\pi^\star}/\bar{T}_{\pi^\star} = N p_{\pi^\star}/T_{\pi^\star}$.

\textbf{(ii) Exact factorization and tail condition.} By definition, $T_i = W_i / q_i$ and $\mathrm{s/cor}_i = T_i / (N p_i) = W_i / (N q_i p_i)$ for $i \in \{0, 1\}$, so
\[
S_{\mathrm{cor}} = \frac{\mathrm{s/cor}_0}{\mathrm{s/cor}_1} = \frac{W_0}{W_1}\cdot\frac{q_1}{q_0}\cdot\frac{p_1}{p_0}.
\]
Under $T(L) = \alpha L + \frac{\beta}{2}L^2$ with $\mu = \mathbb{E}[L]$, $\nu = \mathbb{E}[L^2]$, $\mu' = \mathbb{E}[L']$, and $\nu' = \mathbb{E}[L'^2]$,
\[
\frac{S_{\mathrm{time}}}{S_{\mathrm{token}}}
= \frac{\alpha\mu + \frac{\beta}{2}\nu}{\alpha\mu' + \frac{\beta}{2}\nu'}\cdot\frac{\mu'}{\mu}
= \frac{\alpha + \frac{\beta}{2}(\nu/\mu)}{\alpha + \frac{\beta}{2}(\nu'/\mu')},
\]
which strictly exceeds $1$ iff $\nu'/\mu' < \nu/\mu$. Writing $L' = L - D$ gives $\mu' = \mu - \mathbb{E}[D]$ and $\nu' = \nu - \mathbb{E}[D(L + L')]$, so $\nu'/\mu' < \nu/\mu \iff \mathbb{E}[D(L + L')]/\mathbb{E}[D] > \nu/\mu$ whenever $\mathbb{E}[D] > 0$.
\end{proof}

\subsection{Proof of Theorem~\ref{thm:first-hit} (First-Hitting-Time Identity and Curvature)}
\begin{proof}
Let $\tau = \inf\{t : A_t = 1\}$ with $\inf \emptyset = \infty$. Because $\{\tau = t\}$ and $\{\tau = \infty\}$ partition the sample space and $Y_\pi = Y_t$ on $\{\tau = t\}$ while $Y_\pi = Y_F$ on $\{\tau = \infty\}$,
\[
R_\pi - R_F = \mathbb{E}[Y_F - Y_\pi] = \sum_t \Pr(\tau = t)\,\mathbb{E}[Y_F - Y_t \mid \tau = t].
\]
Since $A_s$ is $\mathcal{F}_s$-measurable for $s \le t$, $\{\tau = t\} \in \mathcal{F}_t$, and the tower property yields $\mathbb{E}[\mathbf{1}_{\tau = t}(Y_F - Y_t)] = \mathbb{E}[\mathbf{1}_{\tau = t} G_t]$, summing to $\mathbb{E}[\mathbf{1}_{\tau < \infty} G_\tau]$. For independent Bernoulli triggers with probability $x$ over $K$ bounded eligible checkpoints, stopping occurs at checkpoint $j$ with geometric probability $x(1-x)^{j-1}$, giving $R(x) - R(0) = \mathbb{E}[\sum_{j=1}^K x(1-x)^{j-1} D_j]$. Differentiating term-by-term at $x = 0$ gives $R'(0) = \mathbb{E}[\sum_j D_j]$ and $R''(0) = -2\,\mathbb{E}[\sum_j (j-1) D_j]$.
\end{proof}

\subsection{Proof of Proposition~\ref{prop:contrastive} (Contrastive Bias Cancellation)}
\begin{proof}
Under $r(h_t, c, a) = \beta_{\mathrm{fmt}}(c) + \phi(h_t, a) + \varepsilon(h_t, a)$, contrasting $\hat{a}$ against any fixed competing alternative $b \ne \hat{a}$ under the identical closing cue $c$ gives
\[
D(h_t, \hat{a}, b) = r(h_t, c, \hat{a}) - r(h_t, c, b) = \phi(h_t, \hat{a}) - \phi(h_t, b) + \Delta\varepsilon,
\]
cancelling $\beta_{\mathrm{fmt}}(c)$ identically. Holding $(\hat{a}, b)$ fixed, rescaling logits by any $\kappa > 0$ for which the numerical stability floor does not bind ($\kappa\,\mathrm{median}_{k \le 5}(\max_{v \ne e} z_v - z_e) \ge 10$) multiplies both $D$ and $g_0(h)$ by $\kappa$, leaving $D_{\mathrm{norm}} = D / g_0(h)$ invariant.
\end{proof}

\section{Experimental Protocol and Baseline Specifications}
\label{app:baselines}

\subsection{Unified Serving Environment, Accounting, and Scoring}
All stopping experiments execute inside the same continuous-batching FlashInfer paged-attention engine~\citep{ye2025flashinfer,kwon2023vllm} using CUDA-graph single-token decode, identical official sampling parameters ($T = 0.6$, $\text{top-}p = 0.95$, max generation budget $16{,}384$ tokens), and deterministic per-request CUDA RNG streams seeded by request index. Every GPU comparison strictly pairs methods on identical hardware (\texttt{NVIDIA A100-80GB PCIe} or \texttt{NVIDIA L40-48GB}) with identical KV block capacities. Logical token work $W_\pi$ sums thinking, post-\texttt{</think>}, kept trial, and every discarded probe token; wall-clock time $T_\pi$ and effective throughput $q_\pi = W_\pi/T_\pi$ absorb all prefill, decode, probe, and preemption-recomputation latency (exact preemption counts per run appear in Appendix~\ref{app:results}). Zero-copy prefix rollback via \texttt{PagedPool.truncate()} restores exact bitwise prefix states (verified to $\max|\Delta z| = 0.000000$ in float32 parity tests).

For the five real-GPU per-token sparse KV attention suites (Table~\ref{tab:approx} and Appendix~\ref{app:sparse}), \textsc{Quest}~\citep{tang2024quest}, \textsc{ReSA-32}~\citep{sun2026resa}, \textsc{SparseRepairer}~\citep{guan2026sparserepairer}, and exact BF16 \textsc{Dense} execute inside our matched paged-KV FlashInfer sparse-attention engine with identical seeds, sampling parameters, and fixed concurrency ($C{=}14$ on A100 \textsc{MATH-500}, $C{=}7$ on L40 \textsc{GPQA-Diamond}, $C{=}5$ on L40 \textsc{AIME 24/25}, max generation $16{,}384$ tokens; $32{,}768$ on AIME).

For answer scoring, unmodified and naturally closed trajectories extract the final answer from the concatenated trajectory text; on capped traces that exhaust the token budget without emitting \texttt{</think>}, in-trace \texttt{\textbackslash boxed\{\}} expressions can still be parsed. On \texttt{Qwen3-8B} AIME 24/25, seven Full-Fixed requests and one \textsc{ContraStop (Dyn-KV)} request receive credit while capped with zero post-thinking tokens; treating such capped zero-post-think traces as unanswered shifts the paired accuracy delta from $-2.08$ pp to $+0.42$ pp. For OlympiadBench~\citep{he2024olympiadbench}, multi-part questions require matching every required gold component; for HumanEval~\citep{chen2021humaneval}, code runs in isolated subprocesses with a $5\text{ s}$ timeout without exposing hidden tests.

\FloatBarrier

\subsection{Baseline Implementations and Single-Engine Adaptations}
All stopping baselines share our continuous-batching FlashInfer engine. Where external repositories rely on multi-sample harnesses or model-specific scripts, we mark matched single-pass adaptations with an asterisk ($^*$) and record exact deltas below:
\begin{itemize}
\item \textbf{\textsc{Full Thinking} (Fixed-$C$ and Dyn-KV):} Unmodified generation under fixed concurrency ($C{=}20$ on A100-80GB, $C{=}14$ for 4B/8B on L40-48GB, $C{=}8$ for 14B on L40-48GB) or our identical dynamic KV-headroom scheduler ($C_{\max}{=}64$ on A100-80GB, $C_{\max}{=}48$ for 4B/8B on L40-48GB, $C_{\max}{=}18$ for 14B on L40-48GB) with lossless recomputation preemption fallback.
\item \textbf{\textsc{s1 Budget Forcing}~\citep{muennighoff2025s1}:} Hard thinking cap $B \in \{2{,}048, 4{,}096\}$ followed by \texttt{\textbackslash n</think>\textbackslash n\textbackslash n}.
\item \textbf{\textsc{NoWait}~\citep{wang2025nowait}:} Suppresses reflection pivot logits (\texttt{Wait}, \texttt{Alternatively}, \texttt{Hmm}, \texttt{Hold}, \texttt{Double}) during thinking.
\item \textbf{\textsc{ThinkBrake}~\citep{song2026thinkbrake}:} Temperature-scaled stop margin $(\max_{v \ne e} z_v - z_e)/T \le 0.1$ on aligned post-boundary logits, followed by natural answer generation.
\item \textbf{\textsc{SyncThink}~\citep{li2026syncthink}:} Aligned stop rank vs.\ $\lfloor \min(t, 8192)\exp(-2 H_t) \rfloor$, followed by natural answer generation.
\item \textbf{\textsc{DEER-Qwen3$^*$}~\citep{yang2026deer}:} Single-engine adaptation inspired by \texttt{vllm-\allowbreak deer-\allowbreak qwen3.py}: triggers on \texttt{Wait} pivots, strips \texttt{Wait} via zero-copy rollback, appends the inside-\texttt{<think>} trial cue, requires geometric-mean token confidence $> 0.95$ and natural \texttt{</think>} within $20$ tokens, and regenerates after \texttt{</think>}. Differs from the external vLLM script in the confidence-token span and unified engine stopping rules. We also evaluate \textsc{DEER-Qwen3$^*$ (Dyn-KV)} and \textsc{DEER-Keep$^*$} (reusing the trial answer).
\item \textbf{\textsc{DTSR-Tag$^*$}~\citep{xiang2026dtsr}:} Lightweight stop-tag proxy checking whether a trial answer naturally emits \texttt{</think>} at reflection pivots, rather than the published $0$--$100$ scalar sufficiency prompt.
\item \textbf{\textsc{Dynasor-CoT}~\citep{fu2025dynasor}:} Default setting probes every $256$ thinking tokens, filtering uncertain responses and stopping on two consecutive agreeing answers. To test tightened accuracy-preserving settings under identical dynamic KV scheduling, we also evaluate \textsc{Dynasor-CoT ($k{=}3$, Dyn-KV)} (stride $512$, streak $3$, $t_{\min}{=}512$) and \textsc{Dynasor-CoT$^+$ (Dyn-KV)} (stride $512$, streak $4$, geometric-mean confidence $\ge 0.90$, $t_{\min}{=}512$).
\item \textbf{\textsc{SABER-Greedy$^*$}~\citep{cheng2026saber}:} Single-pass greedy adaptation probing every $512$ tokens with neutral and adversarial branches ($\alpha{=}0.5, \gamma{=}3.0, \tau{=}0.85$) and trial reuse, rather than the published transition-triggered stochastic multi-sample variant at $\tau{=}0.95$ with regeneration. Under identical dynamic KV scheduling we additionally test two tightened transition-triggered adaptations: \textsc{SABER-Piv$^*$ (Dyn-KV)} (reflection-pivot trigger, $\tau{=}0.95$, confidence $\ge 0.90$, min gap $256$, $t_{\min}{=}512$) and \textsc{SABER-Strict$^*$ (Dyn-KV)} (same plus confidence $\ge 0.95$ and natural \texttt{</think>} termination within $20$ tokens).
\item \textbf{\textsc{Random-Matched}:} Samples target stopping lengths from \textsc{ContraStop}'s empirical thinking-length distribution using an independent RNG stream and terminates with a closing tag. Because it omits probe tokens and its lightweight answer-box extractor can truncate nested braces, its realized thinking length on \textsc{MATH-500} ($1{,}826$ tok) is shorter than \textsc{ContraStop}'s ($2{,}609$ tok).
\end{itemize}

\subsection{Calibration Split, Frozen Hyperparameters, and Statistical Inference}
All \textsc{ContraStop} thresholds were calibrated on a 128-problem development probe split ($50$ MATH-500, $48$ GPQA-Diamond, and $30$ AIME problems across two models; $256$ traces total) and frozen identically across all benchmarks, models, and GPUs: $t_{\min}{=}256$, geometric probe spacing $\max(192, \lfloor 0.18\,t \rfloor)$, max probes $16$ ($+2$ Regime~C reserve), Regime~A $(\delta_A{=}0.33, \gamma_A{=}0.94)$, Regime~B $(t_B{=}1{,}536$, lag $384$ tokens, $\nu_1{=}0.36, \nu_2{=}0.40, \rho{=}0.80, \delta_B{=}0.14)$, Regime~C $(t_C{=}6{,}144$, tightened by $0.83\times$ above $65\%$ KV utilization, accepting on $D_{\mathrm{norm}} \ge 0.12$, candidate recurrence, or deep tail $t \ge 8{,}192$ with $N_t < 0.38$), and coalescing window $4$ steps. On HumanEval, all $158$ triggered requests passed their first twelve-token readiness probe ($34$ discarded tokens each), confirming that code speedup stems primarily from early single-probe exit without trial-code rollouts. OlympiadBench, HumanEval, Qwen3-4B, and Qwen3-14B are 100\% disjoint from the development split; Table~\ref{tab:app_heldout} reports the strictly held-out disjoint complement ($M_{\mathrm{held}}{=}450, 150, 30{\times}4$) for overlapping suites.

All accuracy and token uncertainties are problem-clustered $\mathrm{mean} \pm \mathrm{SE}$ over unique problems $M$. For $\mathrm{s/cor}$ and $S_{\mathrm{cor}}$, reported SEs are conditional problem-clustered bootstrap SEs ($B{=}5{,}000$, seed $0$;~\citealp{efron1994bootstrap}) holding each run's measured whole-run throughput fixed. Paired $p$-values use exact two-sided McNemar tests~\citep{mcnemar1947proportions} on single-draw benchmarks and exact problem-clustered paired sign-flip tests ($10{,}000$ draws) on multi-draw AIME. One-sided 95\% accuracy-loss upper bounds ($\mathrm{UB}_{95}$) appear in Appendix~\ref{app:results}. For Figure~\ref{fig:mechanisms}(c), coverage and unconditional first-hit losses on the 128-problem Qwen3-8B probe split are: Conf $\ge 0.95$ ($68.0\%$ cov, $+8.59$ pp), Nov4\&Conf ($49.2\%$, $+1.56$ pp), Nov4 $<0.40$ ($50.0\%$, $+3.91$ pp), and DEER ($77.3\%$, $+5.47$ pp).

\section{Complete Per-Suite Results and Statistical Audit}
\label{app:results}

This appendix reports the complete problem-clustered audit for every executed workload, including accuracy ($\mathrm{mean} \pm \mathrm{SE}$), paired accuracy difference ($\Delta$Acc), one-sided 95\% upper bound on accuracy loss ($\mathrm{UB}_{95}$), two-sided paired $p$-value (exact McNemar for single-draw benchmarks; problem-clustered sign-flip test over unique problems for multi-draw AIME), logical tokens, preemption count (Pre), live concurrency ($\bar{C}$), whole-run throughput, conditional bootstrap wall-clock $\mathrm{s/cor}$, and speedup $S_{\mathrm{cor}}$. Every suite passed the Theorem~\ref{thm:factorization} exact multiplicative identity check ($<10^{-5}$). Adapted single-engine baselines marked with $^*$ are documented in Appendix~\ref{app:baselines}.

\subsection{Qwen3-8B on GPQA-Diamond (A100-80GB) ($M{=}198$, $N{=}198$)}
All arms executed on \texttt{NVIDIA A100 80GB PCIe} under identical paged-KV capacity and random seeds.
\begin{table}[htbp]
\centering
\caption{Complete statistical breakdown for Qwen3-8B on GPQA-Diamond (A100-80GB).}
\label{tab:app_suite_a100_qwen3_8b_gpqa_diamond}
\scriptsize
\setlength{\tabcolsep}{2.4pt}
\begin{tabular}{lcccccccccc}
\toprule
\rowcolor{hdrgray} Configuration & Acc (\%) & $\Delta$Acc (pp) & $\mathrm{UB}_{95}$ & $p$ & Tok (k) & Pre & $\bar{C}$ & tok/s & $\mathrm{s/cor}$ & $S_{\mathrm{cor}}$ ($\times$) \\
\midrule
Full Thinking (Fixed-$C$) & 54.04\pmerr{3.55} & +0.00\pmerr{0.00} & $+0.00$ & 1.000 & 9.80\pmerr{0.32} & 0 & 18.7 & 775 & 23.38\pmerr{1.97} & 1.00\pmerr{0.00} \\
Full Thinking (Dyn-KV) & 60.10\pmerr{3.49} & +6.06\pmerr{3.33} & $-0.51$ & 0.096 & 9.50\pmerr{0.32} & 17 & 41.4 & 1089 & 14.52\pmerr{1.15} & 1.61\pmerr{0.10} \\
NoWait & 63.64\pmerr{3.43} & +9.60\pmerr{3.00} & $-4.55$ & 0.003 & 8.06\pmerr{0.28} & 0 & 18.8 & 819 & 15.47\pmerr{1.15} & 1.51\pmerr{0.09} \\
s1 Budget (4K) & 56.06\pmerr{3.54} & +2.02\pmerr{2.77} & $+2.53$ & 0.585 & 5.00\pmerr{0.10} & 0 & 19.2 & 992 & 9.00\pmerr{0.63} & 2.60\pmerr{0.16} \\
s1 Budget (2K) & 55.05\pmerr{3.54} & +1.01\pmerr{3.28} & $+4.55$ & 0.878 & 3.42\pmerr{0.12} & 0 & 17.8 & 989 & 6.29\pmerr{0.48} & 3.72\pmerr{0.27} \\
ThinkBrake & 54.04\pmerr{3.55} & +0.00\pmerr{2.15} & $+3.54$ & 1.000 & 9.87\pmerr{0.32} & 0 & 18.7 & 768 & 23.78\pmerr{2.00} & 0.98\pmerr{0.04} \\
SyncThink & 56.06\pmerr{3.54} & +2.02\pmerr{2.02} & $+1.52$ & 0.454 & 9.45\pmerr{0.30} & 0 & 18.4 & 770 & 21.91\pmerr{1.76} & 1.07\pmerr{0.04} \\
DEER-Qwen3$^*$ & 57.58\pmerr{3.52} & +3.54\pmerr{2.31} & $+0.51$ & 0.189 & 8.66\pmerr{0.35} & 0 & 18.4 & 784 & 19.19\pmerr{1.65} & 1.22\pmerr{0.06} \\
DEER-Qwen3$^*$ (Dyn-KV) & 56.57\pmerr{3.53} & +2.53\pmerr{3.16} & $+2.53$ & 0.522 & 8.25\pmerr{0.36} & 6 & 45.1 & 1161 & 12.56\pmerr{1.13} & 1.86\pmerr{0.12} \\
DEER-Keep$^*$ & 56.57\pmerr{3.53} & +2.53\pmerr{2.31} & $+1.52$ & 0.383 & 8.56\pmerr{0.37} & 0 & 18.4 & 779 & 19.42\pmerr{1.72} & 1.20\pmerr{0.06} \\
DTSR-Tag$^*$ & 50.51\pmerr{3.56} & -3.54\pmerr{3.81} & $+9.62$ & 0.427 & 1.87\pmerr{0.10} & 0 & 14.6 & 907 & 4.09\pmerr{0.38} & 5.72\pmerr{0.53} \\
Dynasor-CoT & 35.35\pmerr{3.41} & -18.69\pmerr{4.05} & $+25.25$ & 0.000 & 0.56\pmerr{0.01} & 0 & 19.0 & 1251 & 1.27\pmerr{0.13} & 18.35\pmerr{1.91} \\
Dynasor-CoT ($k{=}3$, Dyn-KV) & 44.95\pmerr{3.54} & -9.09\pmerr{4.06} & $+15.66$ & 0.036 & 1.82\pmerr{0.05} & 0 & 43.0 & 2104 & 1.92\pmerr{0.15} & 12.15\pmerr{1.07} \\
Dynasor-CoT$^+$ (Dyn-KV) & 51.52\pmerr{3.56} & -2.53\pmerr{3.32} & $+8.08$ & 0.542 & 5.64\pmerr{0.31} & 0 & 35.6 & 1206 & 9.07\pmerr{0.88} & 2.58\pmerr{0.20} \\
SABER-Greedy$^*$ & 35.35\pmerr{3.41} & -18.69\pmerr{4.12} & $+25.76$ & 0.000 & 0.59\pmerr{0.01} & 0 & 17.9 & 1222 & 1.36\pmerr{0.14} & 17.16\pmerr{1.85} \\
SABER-Piv$^*$ (Dyn-KV) & 45.45\pmerr{3.55} & -8.59\pmerr{4.04} & $+15.15$ & 0.046 & 4.16\pmerr{0.38} & 4 & 31.4 & 1052 & 8.69\pmerr{1.12} & 2.69\pmerr{0.30} \\
SABER-Strict$^*$ (Dyn-KV) & 45.96\pmerr{3.55} & -8.08\pmerr{4.01} & $+14.65$ & 0.060 & 4.94\pmerr{0.39} & 13 & 30.4 & 1024 & 10.51\pmerr{1.24} & 2.23\pmerr{0.22} \\
Random-Matched (Dyn-KV) & 55.05\pmerr{3.54} & +1.01\pmerr{3.20} & $+4.55$ & 0.875 & 5.71\pmerr{0.19} & 0 & 50.6 & 1528 & 6.79\pmerr{0.51} & 3.45\pmerr{0.24} \\
\rowcolor{ourblue} \textsc{ContraStop} (Fixed-$C$) & 57.07\pmerr{3.53} & +3.03\pmerr{2.57} & $+1.01$ & 0.327 & 7.40\pmerr{0.23} & 0 & 17.8 & 836 & 15.51\pmerr{1.19} & 1.51\pmerr{0.09} \\
\rowcolor{ourbluedeep} \textsc{ContraStop} (Dyn-KV) & 59.60\pmerr{3.50} & +5.56\pmerr{3.45} & $+0.00$ & 0.144 & 7.18\pmerr{0.23} & 0 & 48.1 & 1347 & 8.95\pmerr{0.64} & 2.61\pmerr{0.18} \\
w/o Contrastive $D_{\mathrm{norm}}$ & 45.96\pmerr{3.55} & -8.08\pmerr{3.75} & $+14.14$ & 0.044 & 3.22\pmerr{0.27} & 0 & 34.4 & 1251 & 5.59\pmerr{0.67} & 4.18\pmerr{0.41} \\
w/o $r_{\mathrm{imm}}$ Pre-filter & 59.60\pmerr{3.50} & +5.56\pmerr{3.22} & $-0.51$ & 0.117 & 7.13\pmerr{0.23} & 0 & 42.9 & 1295 & 9.23\pmerr{0.67} & 2.53\pmerr{0.16} \\
w/o Repeated Looping (Reg. B) & 59.09\pmerr{3.50} & +5.05\pmerr{3.26} & $+0.00$ & 0.164 & 7.26\pmerr{0.22} & 0 & 42.3 & 1287 & 9.54\pmerr{0.69} & 2.45\pmerr{0.16} \\
w/o Heavy-Tail Cutoff (Reg. C) & 59.09\pmerr{3.50} & +5.05\pmerr{3.10} & $+0.00$ & 0.143 & 8.81\pmerr{0.30} & 0 & 41.4 & 1140 & 13.09\pmerr{1.04} & 1.79\pmerr{0.12} \\
w/o Batched Probing & 57.07\pmerr{3.53} & +3.03\pmerr{3.27} & $+2.53$ & 0.441 & 7.18\pmerr{0.23} & 0 & 41.8 & 1259 & 9.99\pmerr{0.75} & 2.34\pmerr{0.16} \\
w/ Post-\texttt{</think>} Regen & 61.62\pmerr{3.46} & +7.58\pmerr{3.43} & $-2.02$ & 0.040 & 7.67\pmerr{0.23} & 0 & 42.8 & 1259 & 9.89\pmerr{0.70} & 2.36\pmerr{0.16} \\
\bottomrule
\end{tabular}
\end{table}
\FloatBarrier

\subsection{Qwen3-8B on MATH-500 (A100-80GB) ($M{=}500$, $N{=}500$)}
All arms executed on \texttt{NVIDIA A100 80GB PCIe} under identical paged-KV capacity and random seeds.
\begin{table}[htbp]
\centering
\caption{Complete statistical breakdown for Qwen3-8B on MATH-500 (A100-80GB).}
\label{tab:app_suite_a100_qwen3_8b_math500}
\scriptsize
\setlength{\tabcolsep}{2.4pt}
\begin{tabular}{lcccccccccc}
\toprule
\rowcolor{hdrgray} Configuration & Acc (\%) & $\Delta$Acc (pp) & $\mathrm{UB}_{95}$ & $p$ & Tok (k) & Pre & $\bar{C}$ & tok/s & $\mathrm{s/cor}$ & $S_{\mathrm{cor}}$ ($\times$) \\
\midrule
Full Thinking (Fixed-$C$) & 95.60\pmerr{0.92} & +0.00\pmerr{0.00} & $+0.00$ & 1.000 & 5.24\pmerr{0.18} & 0 & 18.6 & 892 & 6.15\pmerr{0.25} & 1.00\pmerr{0.00} \\
Full Thinking (Dyn-KV) & 95.80\pmerr{0.90} & +0.20\pmerr{0.87} & $+1.20$ & 1.000 & 5.21\pmerr{0.18} & 0 & 50.8 & 1436 & 3.78\pmerr{0.15} & 1.62\pmerr{0.04} \\
NoWait & 95.60\pmerr{0.92} & +0.00\pmerr{0.69} & $+1.20$ & 1.000 & 4.49\pmerr{0.17} & 0 & 18.8 & 910 & 5.16\pmerr{0.22} & 1.19\pmerr{0.02} \\
s1 Budget (4K) & 94.00\pmerr{1.06} & -1.60\pmerr{0.85} & $+3.00$ & 0.096 & 3.67\pmerr{0.07} & 0 & 18.3 & 1024 & 3.82\pmerr{0.10} & 1.61\pmerr{0.04} \\
s1 Budget (2K) & 91.20\pmerr{1.27} & -4.40\pmerr{1.12} & $+6.40$ & 0.000 & 2.71\pmerr{0.06} & 0 & 17.4 & 1031 & 2.88\pmerr{0.09} & 2.14\pmerr{0.06} \\
ThinkBrake & 95.20\pmerr{0.96} & -0.40\pmerr{0.49} & $+1.20$ & 0.688 & 5.21\pmerr{0.18} & 0 & 18.8 & 884 & 6.19\pmerr{0.25} & 0.99\pmerr{0.01} \\
SyncThink & 95.20\pmerr{0.96} & -0.40\pmerr{0.57} & $+1.40$ & 0.727 & 5.15\pmerr{0.17} & 0 & 18.8 & 881 & 6.15\pmerr{0.25} & 1.00\pmerr{0.01} \\
DEER-Qwen3$^*$ & 93.60\pmerr{1.10} & -2.00\pmerr{0.84} & $+3.40$ & 0.031 & 2.82\pmerr{0.14} & 0 & 18.4 & 956 & 3.15\pmerr{0.18} & 1.95\pmerr{0.07} \\
DEER-Qwen3$^*$ (Dyn-KV) & 93.20\pmerr{1.13} & -2.40\pmerr{1.05} & $+4.20$ & 0.036 & 2.86\pmerr{0.14} & 0 & 42.4 & 1475 & 2.08\pmerr{0.12} & 2.96\pmerr{0.11} \\
DEER-Keep$^*$ & 93.40\pmerr{1.11} & -2.20\pmerr{0.91} & $+3.60$ & 0.027 & 2.34\pmerr{0.14} & 0 & 17.8 & 911 & 2.75\pmerr{0.19} & 2.24\pmerr{0.11} \\
DTSR-Tag$^*$ & 93.00\pmerr{1.14} & -2.60\pmerr{0.95} & $+4.20$ & 0.011 & 2.90\pmerr{0.16} & 0 & 17.2 & 869 & 3.59\pmerr{0.22} & 1.72\pmerr{0.07} \\
Dynasor-CoT & 63.40\pmerr{2.16} & -32.20\pmerr{2.17} & $+35.60$ & 0.000 & 0.83\pmerr{0.03} & 0 & 15.9 & 1071 & 1.23\pmerr{0.06} & 5.02\pmerr{0.25} \\
Dynasor-CoT ($k{=}3$, Dyn-KV) & 84.80\pmerr{1.61} & -10.80\pmerr{1.53} & $+13.40$ & 0.000 & 2.15\pmerr{0.05} & 0 & 48.9 & 2193 & 1.16\pmerr{0.03} & 5.32\pmerr{0.17} \\
Dynasor-CoT$^+$ (Dyn-KV) & 92.80\pmerr{1.16} & -2.80\pmerr{0.97} & $+4.40$ & 0.007 & 2.98\pmerr{0.07} & 0 & 53.9 & 2004 & 1.60\pmerr{0.05} & 3.83\pmerr{0.11} \\
SABER-Greedy$^*$ & 56.20\pmerr{2.22} & -39.40\pmerr{2.26} & $+43.20$ & 0.000 & 0.68\pmerr{0.02} & 0 & 15.7 & 1090 & 1.11\pmerr{0.06} & 5.54\pmerr{0.29} \\
SABER-Piv$^*$ (Dyn-KV) & 69.00\pmerr{2.07} & -26.60\pmerr{2.08} & $+30.00$ & 0.000 & 1.09\pmerr{0.07} & 0 & 26.1 & 1423 & 1.11\pmerr{0.08} & 5.55\pmerr{0.37} \\
SABER-Strict$^*$ (Dyn-KV) & 89.00\pmerr{1.40} & -6.60\pmerr{1.31} & $+8.80$ & 0.000 & 2.05\pmerr{0.14} & 0 & 36.4 & 1429 & 1.61\pmerr{0.12} & 3.81\pmerr{0.22} \\
Random-Matched (Dyn-KV) & 71.60\pmerr{2.02} & -24.00\pmerr{2.01} & $+27.40$ & 0.000 & 1.98\pmerr{0.07} & 0 & 42.4 & 1861 & 1.48\pmerr{0.06} & 4.15\pmerr{0.17} \\
\rowcolor{ourblue} \textsc{ContraStop} (Fixed-$C$) & 95.20\pmerr{0.96} & -0.40\pmerr{0.98} & $+2.00$ & 0.839 & 2.79\pmerr{0.14} & 0 & 17.6 & 928 & 3.16\pmerr{0.17} & 1.95\pmerr{0.07} \\
\rowcolor{ourbluedeep} \textsc{ContraStop} (Dyn-KV) & 95.20\pmerr{0.96} & -0.40\pmerr{0.90} & $+2.00$ & 0.824 & 2.82\pmerr{0.14} & 0 & 42.4 & 1505 & 1.97\pmerr{0.11} & 3.12\pmerr{0.12} \\
w/o Contrastive $D_{\mathrm{norm}}$ & 91.80\pmerr{1.23} & -3.80\pmerr{1.17} & $+5.80$ & 0.002 & 1.85\pmerr{0.11} & 0 & 34.2 & 1459 & 1.38\pmerr{0.09} & 4.46\pmerr{0.20} \\
w/o $r_{\mathrm{imm}}$ Pre-filter & 95.60\pmerr{0.92} & +0.00\pmerr{0.94} & $+1.60$ & 1.000 & 2.84\pmerr{0.14} & 0 & 41.3 & 1498 & 1.98\pmerr{0.11} & 3.10\pmerr{0.11} \\
w/o Repeated Looping (Reg. B) & 95.20\pmerr{0.96} & -0.40\pmerr{0.94} & $+2.00$ & 0.832 & 2.77\pmerr{0.13} & 0 & 42.4 & 1506 & 1.93\pmerr{0.11} & 3.18\pmerr{0.12} \\
w/o Heavy-Tail Cutoff (Reg. C) & 96.20\pmerr{0.86} & +0.60\pmerr{0.96} & $+1.00$ & 0.678 & 2.95\pmerr{0.15} & 0 & 42.9 & 1437 & 2.14\pmerr{0.12} & 2.88\pmerr{0.11} \\
w/o Batched Probing & 95.20\pmerr{0.96} & -0.40\pmerr{0.94} & $+2.00$ & 0.832 & 2.81\pmerr{0.14} & 0 & 40.6 & 1426 & 2.07\pmerr{0.12} & 2.97\pmerr{0.11} \\
w/ Post-\texttt{</think>} Regen & 95.80\pmerr{0.90} & +0.20\pmerr{0.83} & $+1.20$ & 1.000 & 3.34\pmerr{0.14} & 0 & 45.3 & 1514 & 2.30\pmerr{0.11} & 2.67\pmerr{0.08} \\
\bottomrule
\end{tabular}
\end{table}
\FloatBarrier

\subsection{DeepSeek-R1-Distill-Llama-8B on AIME 24/25 (L40-48GB) ($M{=}60$, $N{=}240$)}
All arms executed on \texttt{NVIDIA L40} under identical paged-KV capacity and random seeds.
\begin{table}[htbp]
\centering
\caption{Complete statistical breakdown for DeepSeek-R1-Distill-Llama-8B on AIME 24/25 (L40-48GB).}
\label{tab:app_suite_l40_dsr1_llama8b_aime60x4}
\scriptsize
\setlength{\tabcolsep}{2.4pt}
\begin{tabular}{lcccccccccc}
\toprule
\rowcolor{hdrgray} Configuration & Acc (\%) & $\Delta$Acc (pp) & $\mathrm{UB}_{95}$ & $p$ & Tok (k) & Pre & $\bar{C}$ & tok/s & $\mathrm{s/cor}$ & $S_{\mathrm{cor}}$ ($\times$) \\
\midrule
Full Thinking (Fixed-$C$) & 37.92\pmerr{5.02} & +0.00\pmerr{0.00} & $+0.00$ & 1.000 & 11.47\pmerr{0.56} & 0 & 13.4 & 326 & 92.71\pmerr{17.01} & 1.00\pmerr{0.00} \\
Full Thinking (Dyn-KV) & 40.42\pmerr{5.18} & +2.50\pmerr{3.24} & $+2.50$ & 0.537 & 11.16\pmerr{0.59} & 146 & 20.7 & 393 & 70.21\pmerr{12.88} & 1.32\pmerr{0.13} \\
DEER-Qwen3$^*$ & 37.08\pmerr{4.95} & -0.83\pmerr{2.66} & $+5.00$ & 0.870 & 10.89\pmerr{0.65} & 0 & 13.4 & 324 & 90.54\pmerr{17.82} & 1.02\pmerr{0.09} \\
DEER-Qwen3$^*$ (Dyn-KV) & 38.33\pmerr{5.02} & +0.42\pmerr{3.28} & $+5.00$ & 1.000 & 10.70\pmerr{0.63} & 150 & 19.8 & 384 & 72.63\pmerr{14.05} & 1.28\pmerr{0.13} \\
Dynasor-CoT & 2.08\pmerr{0.90} & -35.83\pmerr{4.77} & $+43.33$ & 0.000 & 0.90\pmerr{0.04} & 0 & 12.7 & 487 & 89.15\pmerr{73.19} & 1.04\pmerr{0.39} \\
SABER-Greedy$^*$ & 1.25\pmerr{0.93} & -36.67\pmerr{4.92} & $+44.58$ & 0.000 & 0.90\pmerr{0.05} & 0 & 12.8 & 501 & 144.21\pmerr{122.72} & 0.64\pmerr{0.44} \\
Random-Matched (Dyn-KV) & 31.67\pmerr{4.71} & -6.25\pmerr{2.83} & $+10.83$ & 0.043 & 6.64\pmerr{0.34} & 29 & 26.5 & 520 & 40.29\pmerr{7.85} & 2.30\pmerr{0.20} \\
\rowcolor{ourblue} \textsc{ContraStop} (Fixed-$C$) & 35.83\pmerr{4.84} & -2.08\pmerr{2.74} & $+6.25$ & 0.551 & 9.34\pmerr{0.54} & 0 & 13.3 & 342 & 76.17\pmerr{14.58} & 1.22\pmerr{0.10} \\
\rowcolor{ourbluedeep} \textsc{ContraStop} (Dyn-KV) & 38.33\pmerr{5.02} & +0.42\pmerr{3.49} & $+5.00$ & 1.000 & 8.83\pmerr{0.54} & 76 & 23.6 & 452 & 50.90\pmerr{9.45} & 1.82\pmerr{0.18} \\
\bottomrule
\end{tabular}
\end{table}
\FloatBarrier

\subsection{DeepSeek-R1-Distill-Llama-8B on GPQA-Diamond (L40-48GB) ($M{=}198$, $N{=}198$)}
All arms executed on \texttt{NVIDIA L40} under identical paged-KV capacity and random seeds.
\begin{table}[htbp]
\centering
\caption{Complete statistical breakdown for DeepSeek-R1-Distill-Llama-8B on GPQA-Diamond (L40-48GB).}
\label{tab:app_suite_l40_dsr1_llama8b_gpqa_diamond}
\scriptsize
\setlength{\tabcolsep}{2.4pt}
\begin{tabular}{lcccccccccc}
\toprule
\rowcolor{hdrgray} Configuration & Acc (\%) & $\Delta$Acc (pp) & $\mathrm{UB}_{95}$ & $p$ & Tok (k) & Pre & $\bar{C}$ & tok/s & $\mathrm{s/cor}$ & $S_{\mathrm{cor}}$ ($\times$) \\
\midrule
Full Thinking (Fixed-$C$) & 39.39\pmerr{3.48} & +0.00\pmerr{0.00} & $+0.00$ & 1.000 & 8.81\pmerr{0.32} & 0 & 13.3 & 350 & 63.90\pmerr{6.72} & 1.00\pmerr{0.00} \\
Full Thinking (Dyn-KV) & 41.41\pmerr{3.51} & +2.02\pmerr{3.58} & $+3.54$ & 0.672 & 8.59\pmerr{0.32} & 42 & 22.5 & 449 & 46.18\pmerr{4.81} & 1.38\pmerr{0.14} \\
s1 Budget (4K) & 47.47\pmerr{3.56} & +8.08\pmerr{3.23} & $-3.03$ & 0.020 & 5.25\pmerr{0.21} & 0 & 13.4 & 399 & 27.68\pmerr{2.53} & 2.31\pmerr{0.20} \\
DEER-Qwen3$^*$ & 42.93\pmerr{3.53} & +3.54\pmerr{3.46} & $+2.02$ & 0.382 & 8.55\pmerr{0.33} & 0 & 13.3 & 356 & 55.95\pmerr{5.69} & 1.14\pmerr{0.11} \\
DEER-Qwen3$^*$ (Dyn-KV) & 41.92\pmerr{3.52} & +2.53\pmerr{3.47} & $+3.03$ & 0.560 & 8.11\pmerr{0.33} & 48 & 25.2 & 487 & 39.71\pmerr{4.03} & 1.61\pmerr{0.16} \\
Dynasor-CoT & 32.32\pmerr{3.33} & -7.07\pmerr{4.33} & $+14.14$ & 0.130 & 0.59\pmerr{0.01} & 0 & 12.5 & 484 & 3.77\pmerr{0.41} & 16.97\pmerr{2.26} \\
SABER-Greedy$^*$ & 28.28\pmerr{3.21} & -11.11\pmerr{4.34} & $+18.18$ & 0.015 & 0.62\pmerr{0.02} & 0 & 13.2 & 519 & 4.19\pmerr{0.51} & 15.24\pmerr{2.22} \\
Random-Matched (Dyn-KV) & 45.45\pmerr{3.55} & +6.06\pmerr{3.83} & $+0.00$ & 0.148 & 5.03\pmerr{0.21} & 2 & 32.4 & 659 & 16.79\pmerr{1.51} & 3.81\pmerr{0.40} \\
\rowcolor{ourblue} \textsc{ContraStop} (Fixed-$C$) & 44.44\pmerr{3.54} & +5.05\pmerr{3.18} & $+0.00$ & 0.154 & 6.27\pmerr{0.25} & 0 & 13.4 & 385 & 36.65\pmerr{3.70} & 1.74\pmerr{0.15} \\
\rowcolor{ourbluedeep} \textsc{ContraStop} (Dyn-KV) & 43.43\pmerr{3.53} & +4.04\pmerr{3.85} & $+2.02$ & 0.358 & 6.59\pmerr{0.25} & 29 & 26.6 & 546 & 27.77\pmerr{2.64} & 2.30\pmerr{0.24} \\
\bottomrule
\end{tabular}
\end{table}
\FloatBarrier

\subsection{DeepSeek-R1-Distill-Llama-8B on MATH-500 (L40-48GB) ($M{=}500$, $N{=}500$)}
All arms executed on \texttt{NVIDIA L40} under identical paged-KV capacity and random seeds.
\begin{table}[htbp]
\centering
\caption{Complete statistical breakdown for DeepSeek-R1-Distill-Llama-8B on MATH-500 (L40-48GB).}
\label{tab:app_suite_l40_dsr1_llama8b_math500}
\scriptsize
\setlength{\tabcolsep}{2.4pt}
\begin{tabular}{lcccccccccc}
\toprule
\rowcolor{hdrgray} Configuration & Acc (\%) & $\Delta$Acc (pp) & $\mathrm{UB}_{95}$ & $p$ & Tok (k) & Pre & $\bar{C}$ & tok/s & $\mathrm{s/cor}$ & $S_{\mathrm{cor}}$ ($\times$) \\
\midrule
Full Thinking (Fixed-$C$) & 91.40\pmerr{1.26} & +0.00\pmerr{0.00} & $+0.00$ & 1.000 & 3.98\pmerr{0.17} & 0 & 13.5 & 403 & 10.80\pmerr{0.54} & 1.00\pmerr{0.00} \\
Full Thinking (Dyn-KV) & 90.20\pmerr{1.33} & -1.20\pmerr{1.30} & $+3.40$ & 0.441 & 3.94\pmerr{0.17} & 4 & 29.9 & 616 & 7.09\pmerr{0.38} & 1.52\pmerr{0.06} \\
s1 Budget (4K) & 90.40\pmerr{1.32} & -1.00\pmerr{1.08} & $+2.80$ & 0.458 & 3.37\pmerr{0.12} & 0 & 13.2 & 423 & 8.81\pmerr{0.41} & 1.23\pmerr{0.04} \\
DEER-Qwen3$^*$ & 89.20\pmerr{1.39} & -2.20\pmerr{1.21} & $+4.20$ & 0.099 & 2.99\pmerr{0.17} & 0 & 12.8 & 380 & 8.80\pmerr{0.59} & 1.23\pmerr{0.05} \\
DEER-Qwen3$^*$ (Dyn-KV) & 88.20\pmerr{1.44} & -3.20\pmerr{1.54} & $+5.60$ & 0.052 & 2.78\pmerr{0.16} & 0 & 27.2 & 597 & 5.28\pmerr{0.36} & 2.04\pmerr{0.10} \\
Dynasor-CoT & 60.40\pmerr{2.19} & -31.00\pmerr{2.22} & $+34.80$ & 0.000 & 0.88\pmerr{0.02} & 0 & 13.4 & 516 & 2.82\pmerr{0.11} & 3.83\pmerr{0.18} \\
SABER-Greedy$^*$ & 52.20\pmerr{2.24} & -39.20\pmerr{2.28} & $+43.20$ & 0.000 & 0.71\pmerr{0.02} & 0 & 13.5 & 531 & 2.55\pmerr{0.12} & 4.23\pmerr{0.21} \\
Random-Matched (Dyn-KV) & 61.60\pmerr{2.18} & -29.80\pmerr{2.14} & $+33.40$ & 0.000 & 1.36\pmerr{0.05} & 0 & 33.9 & 940 & 2.35\pmerr{0.12} & 4.59\pmerr{0.23} \\
\rowcolor{ourblue} \textsc{ContraStop} (Fixed-$C$) & 87.80\pmerr{1.47} & -3.60\pmerr{1.41} & $+6.00$ & 0.015 & 2.34\pmerr{0.13} & 0 & 13.2 & 418 & 6.39\pmerr{0.42} & 1.69\pmerr{0.07} \\
\rowcolor{ourbluedeep} \textsc{ContraStop} (Dyn-KV) & 87.40\pmerr{1.49} & -4.00\pmerr{1.46} & $+6.40$ & 0.009 & 2.28\pmerr{0.13} & 0 & 30.6 & 687 & 3.79\pmerr{0.26} & 2.85\pmerr{0.14} \\
\bottomrule
\end{tabular}
\end{table}
\FloatBarrier

\subsection{Qwen3-14B on MATH-500 (L40-48GB) ($M{=}500$, $N{=}500$)}
All arms executed on \texttt{NVIDIA L40} under identical paged-KV capacity and random seeds.
\begin{table}[htbp]
\centering
\caption{Complete statistical breakdown for Qwen3-14B on MATH-500 (L40-48GB).}
\label{tab:app_suite_l40_qwen3_14b_math500}
\scriptsize
\setlength{\tabcolsep}{2.4pt}
\begin{tabular}{lcccccccccc}
\toprule
\rowcolor{hdrgray} Configuration & Acc (\%) & $\Delta$Acc (pp) & $\mathrm{UB}_{95}$ & $p$ & Tok (k) & Pre & $\bar{C}$ & tok/s & $\mathrm{s/cor}$ & $S_{\mathrm{cor}}$ ($\times$) \\
\midrule
Full Thinking (Fixed-$C$) & 96.80\pmerr{0.79} & +0.00\pmerr{0.00} & $+0.00$ & 1.000 & 4.58\pmerr{0.16} & 0 & 7.9 & 158 & 29.96\pmerr{1.21} & 1.00\pmerr{0.00} \\
Full Thinking (Dyn-KV) & 97.00\pmerr{0.76} & +0.20\pmerr{0.60} & $+0.80$ & 1.000 & 4.62\pmerr{0.16} & 43 & 13.6 & 238 & 19.99\pmerr{0.81} & 1.50\pmerr{0.02} \\
DEER-Qwen3$^*$ & 93.60\pmerr{1.10} & -3.20\pmerr{0.93} & $+4.80$ & 0.001 & 2.66\pmerr{0.12} & 0 & 7.8 & 161 & 17.59\pmerr{0.93} & 1.70\pmerr{0.06} \\
DEER-Qwen3$^*$ (Dyn-KV) & 94.60\pmerr{1.01} & -2.20\pmerr{0.82} & $+3.60$ & 0.013 & 2.70\pmerr{0.13} & 6 & 14.8 & 262 & 10.89\pmerr{0.59} & 2.75\pmerr{0.10} \\
\rowcolor{ourblue} \textsc{ContraStop} (Fixed-$C$) & 95.20\pmerr{0.96} & -1.60\pmerr{0.75} & $+2.80$ & 0.057 & 2.19\pmerr{0.13} & 0 & 7.8 & 161 & 14.32\pmerr{0.94} & 2.09\pmerr{0.08} \\
\rowcolor{ourbluedeep} \textsc{ContraStop} (Dyn-KV) & 96.20\pmerr{0.86} & -0.60\pmerr{0.72} & $+1.80$ & 0.581 & 2.17\pmerr{0.13} & 3 & 14.7 & 262 & 8.60\pmerr{0.56} & 3.48\pmerr{0.13} \\
\bottomrule
\end{tabular}
\end{table}
\FloatBarrier

\subsection{Qwen3-4B on MATH-500 (L40-48GB) ($M{=}500$, $N{=}500$)}
All arms executed on \texttt{NVIDIA L40} under identical paged-KV capacity and random seeds.
\begin{table}[htbp]
\centering
\caption{Complete statistical breakdown for Qwen3-4B on MATH-500 (L40-48GB).}
\label{tab:app_suite_l40_qwen3_4b_math500}
\scriptsize
\setlength{\tabcolsep}{2.4pt}
\begin{tabular}{lcccccccccc}
\toprule
\rowcolor{hdrgray} Configuration & Acc (\%) & $\Delta$Acc (pp) & $\mathrm{UB}_{95}$ & $p$ & Tok (k) & Pre & $\bar{C}$ & tok/s & $\mathrm{s/cor}$ & $S_{\mathrm{cor}}$ ($\times$) \\
\midrule
Full Thinking (Fixed-$C$) & 95.20\pmerr{0.96} & +0.00\pmerr{0.00} & $+0.00$ & 1.000 & 4.96\pmerr{0.17} & 0 & 13.5 & 528 & 9.87\pmerr{0.40} & 1.00\pmerr{0.00} \\
Full Thinking (Dyn-KV) & 96.00\pmerr{0.88} & +0.80\pmerr{0.85} & $+0.60$ & 0.481 & 4.98\pmerr{0.18} & 7 & 29.9 & 715 & 7.27\pmerr{0.30} & 1.36\pmerr{0.02} \\
NoWait & 94.80\pmerr{0.99} & -0.40\pmerr{0.85} & $+1.80$ & 0.815 & 4.56\pmerr{0.18} & 0 & 13.4 & 518 & 9.29\pmerr{0.43} & 1.06\pmerr{0.02} \\
s1 Budget (4K) & 93.60\pmerr{1.10} & -1.60\pmerr{0.98} & $+3.20$ & 0.152 & 3.65\pmerr{0.07} & 0 & 13.6 & 646 & 6.05\pmerr{0.17} & 1.63\pmerr{0.04} \\
s1 Budget (2K) & 91.20\pmerr{1.27} & -4.00\pmerr{1.08} & $+5.80$ & 0.000 & 2.65\pmerr{0.05} & 0 & 13.6 & 704 & 4.13\pmerr{0.11} & 2.39\pmerr{0.07} \\
DEER-Qwen3$^*$ & 95.20\pmerr{0.96} & +0.00\pmerr{0.94} & $+1.60$ & 1.000 & 3.59\pmerr{0.16} & 0 & 13.0 & 530 & 7.13\pmerr{0.37} & 1.38\pmerr{0.04} \\
DEER-Qwen3$^*$ (Dyn-KV) & 94.60\pmerr{1.01} & -0.60\pmerr{1.00} & $+2.20$ & 0.690 & 3.63\pmerr{0.17} & 9 & 31.1 & 758 & 5.06\pmerr{0.27} & 1.95\pmerr{0.06} \\
Dynasor-CoT & 64.40\pmerr{2.14} & -30.80\pmerr{2.11} & $+34.40$ & 0.000 & 0.83\pmerr{0.02} & 0 & 12.5 & 777 & 1.65\pmerr{0.07} & 5.98\pmerr{0.27} \\
SABER-Greedy$^*$ & 54.80\pmerr{2.23} & -40.40\pmerr{2.27} & $+44.20$ & 0.000 & 0.68\pmerr{0.02} & 0 & 13.1 & 836 & 1.48\pmerr{0.07} & 6.68\pmerr{0.32} \\
Random-Matched (Dyn-KV) & 67.20\pmerr{2.10} & -28.00\pmerr{2.07} & $+31.40$ & 0.000 & 1.66\pmerr{0.06} & 0 & 36.7 & 1302 & 1.90\pmerr{0.08} & 5.20\pmerr{0.22} \\
\rowcolor{ourblue} \textsc{ContraStop} (Fixed-$C$) & 95.00\pmerr{0.98} & -0.20\pmerr{0.87} & $+1.60$ & 1.000 & 2.36\pmerr{0.12} & 0 & 13.4 & 594 & 4.18\pmerr{0.25} & 2.36\pmerr{0.08} \\
\rowcolor{ourbluedeep} \textsc{ContraStop} (Dyn-KV) & 95.00\pmerr{0.98} & -0.20\pmerr{0.96} & $+1.80$ & 1.000 & 2.31\pmerr{0.12} & 0 & 32.8 & 921 & 2.64\pmerr{0.15} & 3.74\pmerr{0.13} \\
\bottomrule
\end{tabular}
\end{table}
\FloatBarrier

\subsection{Qwen3-8B on AIME 24/25 (L40-48GB) ($M{=}60$, $N{=}240$)}
All arms executed on \texttt{NVIDIA L40} under identical paged-KV capacity and random seeds.
\begin{table}[htbp]
\centering
\caption{Complete statistical breakdown for Qwen3-8B on AIME 24/25 (L40-48GB).}
\label{tab:app_suite_l40_qwen3_8b_aime60x4}
\scriptsize
\setlength{\tabcolsep}{2.4pt}
\begin{tabular}{lcccccccccc}
\toprule
\rowcolor{hdrgray} Configuration & Acc (\%) & $\Delta$Acc (pp) & $\mathrm{UB}_{95}$ & $p$ & Tok (k) & Pre & $\bar{C}$ & tok/s & $\mathrm{s/cor}$ & $S_{\mathrm{cor}}$ ($\times$) \\
\midrule
Full Thinking (Fixed-$C$) & 61.67\pmerr{5.40} & +0.00\pmerr{0.00} & $+0.00$ & 1.000 & 12.43\pmerr{0.50} & 0 & 13.5 & 303 & 66.45\pmerr{8.23} & 1.00\pmerr{0.00} \\
Full Thinking (Dyn-KV) & 62.08\pmerr{5.56} & +0.42\pmerr{1.92} & $+2.92$ & 1.000 & 12.59\pmerr{0.50} & 186 & 20.1 & 356 & 56.89\pmerr{7.06} & 1.17\pmerr{0.04} \\
DEER-Qwen3$^*$ & 59.17\pmerr{5.38} & -2.50\pmerr{2.35} & $+6.25$ & 0.386 & 10.52\pmerr{0.66} & 0 & 13.3 & 305 & 58.28\pmerr{8.47} & 1.14\pmerr{0.06} \\
DEER-Qwen3$^*$ (Dyn-KV) & 58.75\pmerr{5.47} & -2.92\pmerr{2.46} & $+7.08$ & 0.313 & 10.60\pmerr{0.66} & 153 & 20.9 & 372 & 48.51\pmerr{7.14} & 1.37\pmerr{0.08} \\
\rowcolor{ourblue} \textsc{ContraStop} (Fixed-$C$) & 61.67\pmerr{5.56} & +0.00\pmerr{2.14} & $+3.75$ & 1.000 & 8.92\pmerr{0.57} & 0 & 13.1 & 317 & 45.62\pmerr{6.72} & 1.46\pmerr{0.07} \\
\rowcolor{ourbluedeep} \textsc{ContraStop} (Dyn-KV) & 59.58\pmerr{5.51} & -2.08\pmerr{2.00} & $+5.42$ & 0.426 & 8.88\pmerr{0.60} & 64 & 21.8 & 404 & 36.91\pmerr{5.82} & 1.80\pmerr{0.10} \\
\bottomrule
\end{tabular}
\end{table}
\FloatBarrier

\subsection{Qwen3-8B on GPQA-Diamond (L40-48GB) ($M{=}198$, $N{=}198$)}
All arms executed on \texttt{NVIDIA L40} under identical paged-KV capacity and random seeds.
\begin{table}[htbp]
\centering
\caption{Complete statistical breakdown for Qwen3-8B on GPQA-Diamond (L40-48GB).}
\label{tab:app_suite_l40_qwen3_8b_gpqa_diamond}
\scriptsize
\setlength{\tabcolsep}{2.4pt}
\begin{tabular}{lcccccccccc}
\toprule
\rowcolor{hdrgray} Configuration & Acc (\%) & $\Delta$Acc (pp) & $\mathrm{UB}_{95}$ & $p$ & Tok (k) & Pre & $\bar{C}$ & tok/s & $\mathrm{s/cor}$ & $S_{\mathrm{cor}}$ ($\times$) \\
\midrule
Full Thinking (Fixed-$C$) & 55.56\pmerr{3.54} & +0.00\pmerr{0.00} & $+0.00$ & 1.000 & 9.75\pmerr{0.31} & 0 & 13.5 & 322 & 54.40\pmerr{4.45} & 1.00\pmerr{0.00} \\
Full Thinking (Dyn-KV) & 56.57\pmerr{3.53} & +1.01\pmerr{2.68} & $+3.54$ & 0.851 & 9.74\pmerr{0.32} & 86 & 22.5 & 406 & 42.44\pmerr{3.42} & 1.28\pmerr{0.07} \\
s1 Budget (4K) & 55.05\pmerr{3.54} & -0.51\pmerr{3.08} & $+5.56$ & 1.000 & 5.02\pmerr{0.11} & 0 & 13.5 & 399 & 22.85\pmerr{1.63} & 2.38\pmerr{0.15} \\
DEER-Qwen3$^*$ & 55.56\pmerr{3.54} & +0.00\pmerr{2.77} & $+4.55$ & 1.000 & 8.97\pmerr{0.36} & 0 & 13.3 & 325 & 49.69\pmerr{4.35} & 1.09\pmerr{0.06} \\
DEER-Qwen3$^*$ (Dyn-KV) & 54.04\pmerr{3.55} & -1.52\pmerr{2.82} & $+6.06$ & 0.720 & 8.70\pmerr{0.36} & 44 & 23.3 & 423 & 38.12\pmerr{3.56} & 1.43\pmerr{0.09} \\
Dynasor-CoT & 34.85\pmerr{3.39} & -20.71\pmerr{4.25} & $+27.78$ & 0.000 & 0.57\pmerr{0.01} & 0 & 13.1 & 483 & 3.39\pmerr{0.35} & 16.03\pmerr{1.80} \\
SABER-Greedy$^*$ & 36.36\pmerr{3.43} & -19.19\pmerr{4.07} & $+25.76$ & 0.000 & 0.59\pmerr{0.01} & 0 & 12.7 & 483 & 3.36\pmerr{0.33} & 16.18\pmerr{1.68} \\
Random-Matched (Dyn-KV) & 54.55\pmerr{3.55} & -1.01\pmerr{3.28} & $+6.57$ & 0.878 & 5.48\pmerr{0.17} & 6 & 33.9 & 645 & 15.56\pmerr{1.15} & 3.50\pmerr{0.24} \\
\rowcolor{ourblue} \textsc{ContraStop} (Fixed-$C$) & 61.11\pmerr{3.47} & +5.56\pmerr{2.97} & $-1.01$ & 0.090 & 7.44\pmerr{0.22} & 0 & 13.3 & 356 & 34.23\pmerr{2.47} & 1.59\pmerr{0.09} \\
\rowcolor{ourbluedeep} \textsc{ContraStop} (Dyn-KV) & 60.10\pmerr{3.49} & +4.55\pmerr{2.98} & $+0.51$ & 0.175 & 6.97\pmerr{0.22} & 21 & 27.1 & 528 & 21.98\pmerr{1.52} & 2.48\pmerr{0.14} \\
\bottomrule
\end{tabular}
\end{table}
\FloatBarrier

\subsection{Qwen3-8B on HumanEval (L40-48GB) ($M{=}164$, $N{=}164$)}
All arms executed on \texttt{NVIDIA L40} under identical paged-KV capacity and random seeds.
\begin{table}[htbp]
\centering
\caption{Complete statistical breakdown for Qwen3-8B on HumanEval (L40-48GB).}
\label{tab:app_suite_l40_qwen3_8b_humaneval}
\scriptsize
\setlength{\tabcolsep}{2.4pt}
\begin{tabular}{lcccccccccc}
\toprule
\rowcolor{hdrgray} Configuration & Acc (\%) & $\Delta$Acc (pp) & $\mathrm{UB}_{95}$ & $p$ & Tok (k) & Pre & $\bar{C}$ & tok/s & $\mathrm{s/cor}$ & $S_{\mathrm{cor}}$ ($\times$) \\
\midrule
Full Thinking (Fixed-$C$) & 90.24\pmerr{2.32} & +0.00\pmerr{0.00} & $+0.00$ & 1.000 & 3.32\pmerr{0.22} & 0 & 11.1 & 350 & 10.53\pmerr{0.85} & 1.00\pmerr{0.00} \\
Full Thinking (Dyn-KV) & 91.46\pmerr{2.19} & +1.22\pmerr{1.93} & $+1.83$ & 0.754 & 3.53\pmerr{0.26} & 0 & 24.8 & 560 & 6.89\pmerr{0.62} & 1.53\pmerr{0.10} \\
NoWait & 90.24\pmerr{2.32} & +0.00\pmerr{1.73} & $+3.05$ & 1.000 & 3.06\pmerr{0.24} & 0 & 11.3 & 344 & 9.85\pmerr{0.96} & 1.07\pmerr{0.06} \\
s1 Budget (4K) & 89.63\pmerr{2.39} & -0.61\pmerr{2.03} & $+4.27$ & 1.000 & 2.68\pmerr{0.10} & 0 & 13.4 & 438 & 6.81\pmerr{0.35} & 1.55\pmerr{0.09} \\
s1 Budget (2K) & 91.46\pmerr{2.19} & +1.22\pmerr{2.12} & $+2.44$ & 0.774 & 1.95\pmerr{0.05} & 0 & 13.3 & 459 & 4.64\pmerr{0.17} & 2.27\pmerr{0.15} \\
ThinkBrake & 89.63\pmerr{2.39} & -0.61\pmerr{1.62} & $+3.05$ & 1.000 & 3.51\pmerr{0.26} & 0 & 11.7 & 349 & 11.23\pmerr{1.03} & 0.94\pmerr{0.05} \\
SyncThink & 91.46\pmerr{2.19} & +1.22\pmerr{1.50} & $+1.22$ & 0.688 & 3.42\pmerr{0.23} & 0 & 12.2 & 367 & 10.20\pmerr{0.81} & 1.03\pmerr{0.05} \\
Random-Matched (Dyn-KV) & 91.46\pmerr{2.19} & +1.22\pmerr{2.12} & $+2.44$ & 0.774 & 0.80\pmerr{0.01} & 0 & 36.9 & 1084 & 0.81\pmerr{0.02} & 13.04\pmerr{0.93} \\
\rowcolor{ourblue} \textsc{ContraStop} (Fixed-$C$) & 90.85\pmerr{2.26} & +0.61\pmerr{2.37} & $+3.05$ & 1.000 & 0.81\pmerr{0.01} & 0 & 13.3 & 492 & 1.82\pmerr{0.05} & 5.79\pmerr{0.42} \\
\rowcolor{ourbluedeep} \textsc{ContraStop} (Dyn-KV) & 92.68\pmerr{2.04} & +2.44\pmerr{2.28} & $+1.22$ & 0.424 & 0.82\pmerr{0.01} & 0 & 36.5 & 1084 & 0.82\pmerr{0.02} & 12.90\pmerr{0.96} \\
\bottomrule
\end{tabular}
\end{table}
\FloatBarrier

\subsection{Qwen3-8B on OlympiadBench (L40-48GB) ($M{=}674$, $N{=}674$)}
All arms executed on \texttt{NVIDIA L40} under identical paged-KV capacity and random seeds.
\begin{table}[htbp]
\centering
\caption{Complete statistical breakdown for Qwen3-8B on OlympiadBench (L40-48GB).}
\label{tab:app_suite_l40_qwen3_8b_olympiad_bench}
\scriptsize
\setlength{\tabcolsep}{2.4pt}
\begin{tabular}{lcccccccccc}
\toprule
\rowcolor{hdrgray} Configuration & Acc (\%) & $\Delta$Acc (pp) & $\mathrm{UB}_{95}$ & $p$ & Tok (k) & Pre & $\bar{C}$ & tok/s & $\mathrm{s/cor}$ & $S_{\mathrm{cor}}$ ($\times$) \\
\midrule
Full Thinking (Fixed-$C$) & 74.33\pmerr{1.68} & +0.00\pmerr{0.00} & $+0.00$ & 1.000 & 9.38\pmerr{0.20} & 3 & 13.9 & 323 & 39.09\pmerr{1.58} & 1.00\pmerr{0.00} \\
Full Thinking (Dyn-KV) & 73.44\pmerr{1.70} & -0.89\pmerr{1.03} & $+2.52$ & 0.471 & 9.38\pmerr{0.20} & 294 & 23.3 & 408 & 31.31\pmerr{1.27} & 1.25\pmerr{0.02} \\
s1 Budget (4K) & 69.29\pmerr{1.78} & -5.04\pmerr{1.30} & $+7.12$ & 0.000 & 4.96\pmerr{0.06} & 0 & 13.7 & 406 & 17.63\pmerr{0.58} & 2.22\pmerr{0.05} \\
DEER-Qwen3$^*$ & 72.40\pmerr{1.72} & -1.93\pmerr{1.23} & $+3.86$ & 0.148 & 6.84\pmerr{0.22} & 0 & 13.8 & 331 & 28.55\pmerr{1.41} & 1.37\pmerr{0.04} \\
Random-Matched (Dyn-KV) & 52.67\pmerr{1.92} & -21.66\pmerr{1.71} & $+24.33$ & 0.000 & 4.31\pmerr{0.14} & 2 & 33.6 & 617 & 13.26\pmerr{0.62} & 2.95\pmerr{0.11} \\
\rowcolor{ourblue} \textsc{ContraStop} (Fixed-$C$) & 72.11\pmerr{1.73} & -2.23\pmerr{1.25} & $+4.30$ & 0.096 & 5.89\pmerr{0.18} & 0 & 13.6 & 348 & 23.46\pmerr{1.16} & 1.67\pmerr{0.04} \\
\rowcolor{ourbluedeep} \textsc{ContraStop} (Dyn-KV) & 71.22\pmerr{1.75} & -3.12\pmerr{1.38} & $+5.34$ & 0.031 & 5.87\pmerr{0.18} & 62 & 27.1 & 494 & 16.70\pmerr{0.82} & 2.34\pmerr{0.07} \\
\bottomrule
\end{tabular}
\end{table}
\FloatBarrier

\subsection{Exact Serving Speedup Factorization ($2\times 2$ Factorial)}
\label{app:factorial}
Table~\ref{tab:app_factorial} reports the exact three-factor decomposition $S_{\mathrm{cor}} = (W_0/W_1)\cdot(q_1/q_0)\cdot(p_1/p_0)$ from Theorem~\ref{thm:factorization} across both primary A100 workloads, isolating algorithmic work reduction ($W_0/W_1$) from dynamic KV-headroom concurrency scaling ($q_1/q_0$).
\begin{table}[htbp]
\centering
\caption{Exact Theorem~\ref{thm:factorization} three-factor decomposition on \texttt{Qwen3-8B} (\texttt{A100-80GB}, $\mathrm{mean} \pm \mathrm{SE}$).}
\label{tab:app_factorial}
\scriptsize
\setlength{\tabcolsep}{3.0pt}
\resizebox{\textwidth}{!}{%
\begin{tabular}{llccccccc}
\toprule
\rowcolor{hdrgray} Workload & Configuration & Acc (\%) & Tok (k) & $W_0/W_1$ & $q_1/q_0$ & $p_1/p_0$ & $\mathrm{s/cor}$ & $S_{\mathrm{cor}}$ ($\times$) \\
\midrule
Qwen3-8B / MATH-500 (A100) & Full Thinking (Fixed-$C$) & 95.60\pmerr{0.92} & 5.24\pmerr{0.18} & $1.00\times$ & $1.00\times$ & $1.00\times$ & 6.15\pmerr{0.25} & 1.00\pmerr{0.00} \\
 & Full Thinking (Dyn-KV) & 95.80\pmerr{0.90} & 5.21\pmerr{0.18} & $1.01\times$ & $1.61\times$ & $1.00\times$ & 3.78\pmerr{0.15} & 1.62\pmerr{0.04} \\
 & DEER-Qwen3$^*$ & 93.60\pmerr{1.10} & 2.82\pmerr{0.14} & $1.86\times$ & $1.07\times$ & $0.98\times$ & 3.15\pmerr{0.18} & 1.95\pmerr{0.07} \\
 & DEER-Qwen3$^*$ (Dyn-KV) & 93.20\pmerr{1.13} & 2.86\pmerr{0.14} & $1.83\times$ & $1.65\times$ & $0.97\times$ & 2.08\pmerr{0.12} & 2.96\pmerr{0.11} \\
\rowcolor{ourblue}  & \textsc{ContraStop} (Fixed-$C$) & 95.20\pmerr{0.96} & 2.79\pmerr{0.14} & $1.88\times$ & $1.04\times$ & $1.00\times$ & 3.16\pmerr{0.17} & 1.95\pmerr{0.07} \\
\rowcolor{ourbluedeep}  & \textbf{\textsc{ContraStop} (Dyn-KV)} & 95.20\pmerr{0.96} & 2.82\pmerr{0.14} & $1.86\times$ & $1.69\times$ & $1.00\times$ & 1.97\pmerr{0.11} & \textbf{3.12}\pmerr{0.12} \\
\midrule
Qwen3-8B / GPQA-D (A100) & Full Thinking (Fixed-$C$) & 54.04\pmerr{3.55} & 9.80\pmerr{0.32} & $1.00\times$ & $1.00\times$ & $1.00\times$ & 23.38\pmerr{1.97} & 1.00\pmerr{0.00} \\
 & Full Thinking (Dyn-KV) & 60.10\pmerr{3.49} & 9.50\pmerr{0.32} & $1.03\times$ & $1.40\times$ & $1.11\times$ & 14.52\pmerr{1.15} & 1.61\pmerr{0.10} \\
 & DEER-Qwen3$^*$ & 57.58\pmerr{3.52} & 8.66\pmerr{0.35} & $1.13\times$ & $1.01\times$ & $1.07\times$ & 19.19\pmerr{1.65} & 1.22\pmerr{0.06} \\
 & DEER-Qwen3$^*$ (Dyn-KV) & 56.57\pmerr{3.53} & 8.25\pmerr{0.36} & $1.19\times$ & $1.50\times$ & $1.05\times$ & 12.56\pmerr{1.13} & 1.86\pmerr{0.12} \\
\rowcolor{ourblue}  & \textsc{ContraStop} (Fixed-$C$) & 57.07\pmerr{3.53} & 7.40\pmerr{0.23} & $1.32\times$ & $1.08\times$ & $1.06\times$ & 15.51\pmerr{1.19} & 1.51\pmerr{0.09} \\
\rowcolor{ourbluedeep}  & \textbf{\textsc{ContraStop} (Dyn-KV)} & 59.60\pmerr{3.50} & 7.18\pmerr{0.23} & $1.36\times$ & $1.74\times$ & $1.10\times$ & 8.95\pmerr{0.64} & \textbf{2.61}\pmerr{0.18} \\
\bottomrule
\end{tabular}%
}
\end{table}
\FloatBarrier

\subsection{Strictly Held-Out Disjoint Complement Audit}
\label{app:heldout}
To verify zero overfitting from calibrating the single frozen threshold set on the 128-problem development probe split (50 MATH-500, 48 GPQA-Diamond, and 30 AIME problems; OlympiadBench, HumanEval, Qwen3-4B, and Qwen3-14B are 100\% disjoint), Table~\ref{tab:app_heldout} reports accuracy and logical tokens exclusively on the untouched complement ($M_{\mathrm{held}} = 450, 150, 30\times 4$).
\begin{table}[htbp]
\centering
\caption{Strictly held-out disjoint complement accuracy and logical token count excluding all 128 development probe problems ($\mathrm{mean} \pm \mathrm{SE}$).}
\label{tab:app_heldout}
\scriptsize
\setlength{\tabcolsep}{3.0pt}
\resizebox{\textwidth}{!}{%
\begin{tabular}{lccccc>{\columncolor{ourblue}}c>{\columncolor{ourblue}}c}
\toprule
\rowcolor{hdrgray}  & & \multicolumn{2}{c}{Full Thinking (Fixed-$C$)} & \multicolumn{2}{c}{DEER-Qwen3$^*$ (Dyn-KV)} & \multicolumn{2}{>{\columncolor{ourbluedeep}}c}{\textbf{\textsc{ContraStop} (Dyn-KV)}} \\
\cmidrule(lr){3-4} \cmidrule(lr){5-6} \cmidrule(lr){7-8}
\rowcolor{hdrgray} Workload & $M_{\mathrm{held}}$ & Acc (\%) & Tok (k) & Acc (\%) & Tok (k) & \multicolumn{1}{>{\columncolor{ourbluedeep}}c}{Acc (\%)} & \multicolumn{1}{>{\columncolor{ourbluedeep}}c}{Tok (k)} \\
\midrule
Qwen3-8B / MATH-500 (A100) & 450 & 95.33\pmerr{1.00} & 5.31\pmerr{0.19} & 92.89\pmerr{1.21} & 2.91\pmerr{0.15} & \textbf{94.89}\pmerr{1.04} & \textbf{2.86}\pmerr{0.15} \\
Qwen3-8B / GPQA-D (A100) & 150 & 54.00\pmerr{4.08} & 9.66\pmerr{0.35} & 55.33\pmerr{4.07} & 8.42\pmerr{0.41} & \textbf{58.00}\pmerr{4.04} & \textbf{7.19}\pmerr{0.26} \\
Qwen3-8B / AIME 24/25 (L40) & 30 & 58.33\pmerr{7.42} & 12.81\pmerr{0.65} & 59.17\pmerr{7.63} & 10.75\pmerr{0.83} & \textbf{56.67}\pmerr{7.57} & \textbf{9.30}\pmerr{0.80} \\
DSR1-Llama-8B / MATH-500 (L40) & 450 & 92.00\pmerr{1.28} & 3.98\pmerr{0.18} & 88.22\pmerr{1.52} & 2.80\pmerr{0.17} & \textbf{87.78}\pmerr{1.55} & \textbf{2.29}\pmerr{0.14} \\
DSR1-Llama-8B / GPQA-D (L40) & 150 & 39.33\pmerr{4.00} & 8.41\pmerr{0.34} & 44.00\pmerr{4.07} & 7.81\pmerr{0.38} & \textbf{43.33}\pmerr{4.06} & \textbf{6.51}\pmerr{0.28} \\
DSR1-Llama-8B / AIME 24/25 (L40) & 30 & 33.33\pmerr{6.03} & 12.09\pmerr{0.73} & 35.00\pmerr{6.74} & 11.54\pmerr{0.83} & \textbf{34.17}\pmerr{7.14} & \textbf{9.29}\pmerr{0.65} \\
\bottomrule
\end{tabular}%
}
\end{table}
\FloatBarrier

\subsection{Complete Five-Suite Per-Token Sparse Attention Audit}
\label{app:sparse}
Table~\ref{tab:app_sparse} reports the full five-suite audit of per-token sparse KV attention (\textsc{Quest}, \textsc{ReSA-32}, and \textsc{SparseRepairer}) against matched-concurrency exact dense attention, including generation-cap hit rates and wall-clock $\mathrm{s/cor}$. Across all five suites, \textsc{Quest} ($B{=}1024$) raises decode throughput ($q_1/q_0 = 1.14\times$--$1.27\times$) yet inflates reasoning length ($W_1/W_0 = 1.11\times$--$1.20\times$), multiplies cap hits, reduces accuracy, and falls into the double-inferior regime ($S_{\mathrm{cor}} = 0.77\times$--$0.98\times$).
\begin{table}[htbp]
\centering
\caption{Complete five-suite real-GPU audit of per-token sparse KV attention versus exact dense attention ($\mathrm{mean} \pm \mathrm{SE}$). Shaded rows mark double-inferior inversion ($S_{\mathrm{cor}} < 1.00\times$).}
\label{tab:app_sparse}
\scriptsize
\setlength{\tabcolsep}{2.4pt}
\resizebox{\textwidth}{!}{%
\begin{tabular}{llccccccc}
\toprule
\rowcolor{hdrgray} Workload & Method & Acc (\%) $\uparrow$ & Tok (k) $\downarrow$ & $W_1/W_0$ $\downarrow$ & Cap (\%) $\downarrow$ & tok/s ($q_1/q_0$) & $\mathrm{s/cor}$ $\downarrow$ & $S_{\mathrm{cor}}$ ($\times$) $\uparrow$ \\
\midrule
Qwen3-8B / MATH-500 (A100, $M{=}500$) & Dense (Exact BF16) & 95.60\pmerr{0.92} & 5.18\pmerr{0.18} & 1.00\pmerr{0.00} & 4.60\pmerr{0.94} & 565 ($1.00\times$) & 9.59\pmerr{0.38} & 1.00\pmerr{0.00} \\
\rowcolor{failred}  & Quest ($B{=}1024$) & 93.00\pmerr{1.14} & 5.86\pmerr{0.21} & 1.13\pmerr{0.02} & 8.60\pmerr{1.26} & 646 ($1.14\times$) & 9.75\pmerr{0.43} & 0.98\pmerr{0.02} \\
 & Quest ($B{=}2048$) & 94.00\pmerr{1.06} & 5.47\pmerr{0.19} & 1.06\pmerr{0.01} & 6.60\pmerr{1.11} & 614 ($1.09\times$) & 9.48\pmerr{0.41} & 1.01\pmerr{0.02} \\
 & ReSA-32 ($B{=}1024$) & 94.80\pmerr{0.99} & 5.24\pmerr{0.18} & 1.01\pmerr{0.02} & 5.20\pmerr{0.99} & 585 ($1.03\times$) & 9.45\pmerr{0.40} & 1.01\pmerr{0.02} \\
 & SparseRepairer ($B{=}1024$) & 96.00\pmerr{0.88} & 5.22\pmerr{0.18} & 1.01\pmerr{0.02} & 5.00\pmerr{0.98} & 543 ($0.96\times$) & 10.01\pmerr{0.40} & 0.96\pmerr{0.02} \\
\midrule
Qwen3-8B / GPQA-D (L40, $M{=}198$) & Dense (Exact BF16) & 60.61\pmerr{3.48} & 9.73\pmerr{0.31} & 1.00\pmerr{0.00} & 9.09\pmerr{2.05} & 189 ($1.00\times$) & 84.86\pmerr{6.40} & 1.00\pmerr{0.00} \\
\rowcolor{failred}  & Quest ($B{=}1024$) & 50.51\pmerr{3.56} & 11.22\pmerr{0.36} & 1.15\pmerr{0.02} & 33.33\pmerr{3.36} & 229 ($1.21\times$) & 97.00\pmerr{9.12} & 0.87\pmerr{0.06} \\
 & Quest ($B{=}2048$) & 57.07\pmerr{3.53} & 10.13\pmerr{0.34} & 1.04\pmerr{0.02} & 17.17\pmerr{2.69} & 218 ($1.15\times$) & 81.38\pmerr{6.87} & 1.04\pmerr{0.06} \\
 & ReSA-32 ($B{=}1024$) & 55.05\pmerr{3.54} & 9.92\pmerr{0.33} & 1.02\pmerr{0.02} & 14.65\pmerr{2.52} & 215 ($1.14\times$) & 83.67\pmerr{7.13} & 1.01\pmerr{0.07} \\
 & SparseRepairer ($B{=}1024$) & 59.60\pmerr{3.50} & 9.87\pmerr{0.33} & 1.01\pmerr{0.02} & 13.64\pmerr{2.45} & 197 ($1.04\times$) & 83.98\pmerr{6.49} & 1.01\pmerr{0.06} \\
\midrule
Qwen3-8B / AIME 24/25 (L40, $M{=}60$) & Dense (Exact BF16) & 68.33\pmerr{6.06} & 15.24\pmerr{0.93} & 1.00\pmerr{0.00} & 26.67\pmerr{5.76} & 132 ($1.00\times$) & 169.26\pmerr{23.71} & 1.00\pmerr{0.00} \\
\rowcolor{failred}  & Quest ($B{=}1024$) & 55.00\pmerr{6.48} & 18.34\pmerr{0.99} & 1.20\pmerr{0.05} & 53.33\pmerr{6.49} & 166 ($1.26\times$) & 201.13\pmerr{34.23} & 0.84\pmerr{0.08} \\
 & Quest ($B{=}2048$) & 70.00\pmerr{5.97} & 16.05\pmerr{0.96} & 1.05\pmerr{0.04} & 30.00\pmerr{5.97} & 161 ($1.22\times$) & 142.38\pmerr{19.06} & 1.19\pmerr{0.09} \\
 & ReSA-32 ($B{=}1024$) & 68.33\pmerr{6.06} & 15.39\pmerr{0.95} & 1.01\pmerr{0.04} & 26.67\pmerr{5.76} & 157 ($1.19\times$) & 143.16\pmerr{20.41} & 1.18\pmerr{0.11} \\
 & SparseRepairer ($B{=}1024$) & 65.00\pmerr{6.21} & 15.78\pmerr{0.94} & 1.04\pmerr{0.03} & 26.67\pmerr{5.76} & 144 ($1.10\times$) & 168.15\pmerr{24.80} & 1.01\pmerr{0.08} \\
\midrule
DSR1-Llama-8B / GPQA-D (L40, $M{=}198$) & Dense (Exact BF16) & 47.47\pmerr{3.56} & 8.64\pmerr{0.32} & 1.00\pmerr{0.00} & 9.60\pmerr{2.10} & 211 ($1.00\times$) & 86.24\pmerr{7.91} & 1.00\pmerr{0.00} \\
\rowcolor{failred}  & Quest ($B{=}1024$) & 34.34\pmerr{3.38} & 9.56\pmerr{0.36} & 1.11\pmerr{0.04} & 21.21\pmerr{2.91} & 250 ($1.19\times$) & 111.35\pmerr{13.42} & 0.77\pmerr{0.09} \\
 & Quest ($B{=}2048$) & 44.44\pmerr{3.54} & 8.30\pmerr{0.33} & 0.96\pmerr{0.03} & 12.63\pmerr{2.37} & 244 ($1.16\times$) & 76.66\pmerr{7.64} & 1.13\pmerr{0.11} \\
 & ReSA-32 ($B{=}1024$) & 43.94\pmerr{3.54} & 7.97\pmerr{0.30} & 0.92\pmerr{0.03} & 6.57\pmerr{1.77} & 236 ($1.12\times$) & 76.98\pmerr{7.38} & 1.12\pmerr{0.12} \\
 & SparseRepairer ($B{=}1024$) & 38.38\pmerr{3.46} & 8.32\pmerr{0.32} & 0.96\pmerr{0.03} & 8.08\pmerr{1.94} & 209 ($0.99\times$) & 103.81\pmerr{11.20} & 0.83\pmerr{0.08} \\
\midrule
DSR1-Llama-8B / AIME 24/25 (L40, $M{=}60$) & Dense (Exact BF16) & 45.00\pmerr{6.48} & 12.45\pmerr{0.93} & 1.00\pmerr{0.00} & 13.33\pmerr{4.43} & 146 ($1.00\times$) & 190.05\pmerr{40.81} & 1.00\pmerr{0.00} \\
\rowcolor{failred}  & Quest ($B{=}1024$) & 40.00\pmerr{6.38} & 14.87\pmerr{1.12} & 1.19\pmerr{0.08} & 35.00\pmerr{6.21} & 186 ($1.27\times$) & 200.42\pmerr{46.28} & 0.95\pmerr{0.16} \\
 & Quest ($B{=}2048$) & 38.33\pmerr{6.33} & 15.08\pmerr{1.09} & 1.21\pmerr{0.06} & 33.33\pmerr{6.14} & 181 ($1.24\times$) & 217.46\pmerr{51.62} & 0.87\pmerr{0.15} \\
 & ReSA-32 ($B{=}1024$) & 35.00\pmerr{6.21} & 13.55\pmerr{0.93} & 1.09\pmerr{0.06} & 15.00\pmerr{4.65} & 172 ($1.18\times$) & 224.58\pmerr{56.83} & 0.85\pmerr{0.15} \\
 & SparseRepairer ($B{=}1024$) & 43.33\pmerr{6.45} & 13.28\pmerr{0.98} & 1.07\pmerr{0.06} & 11.67\pmerr{4.18} & 154 ($1.06\times$) & 198.58\pmerr{43.88} & 0.96\pmerr{0.17} \\
\bottomrule
\end{tabular}%
}
\end{table}
\FloatBarrier

\subsection{Single-Engine Approximate-Inference Causal Intervention Audit}
\label{app:approx_intervention}
Table~\ref{tab:app_approx_int} reports the complete paired statistical audit for the single-engine $3\times 2$ factorial comparing exact BF16, \texttt{torchao} INT4 (W4A16, group size 128), and \textsc{Quest} ($B{=}1024$) with and without \textsc{ContraStop} inside the exact same \texttt{FlashInfer} Dyn-KV engine on \texttt{Qwen3-8B} (\texttt{A100-80GB}, identical $16{,}384$ cap and seeds). Both approximation families inflate tokens, multiply cap hits, and lose accuracy; adding \textsc{ContraStop} eliminates cap spikes and nearly doubles speed on all three modes, while exact intermediate decode ($e{=}0$) preserves the highest accuracy.
\begin{table}[htbp]
\centering
\caption{Complete paired statistical audit of the single-engine $3\times 2$ causal intervention on \texttt{Qwen3-8B} (\texttt{A100-80GB}, $\mathrm{mean} \pm \mathrm{SE}$; $p_{\mathrm{BF}}$ and $p_{\mathrm{mode}}$ are exact McNemar $p$-values vs.\ Exact BF16 Full and vs.\ matched-mode Full; $S_{\mathrm{mode}}$ is within-mode speedup from adding \textsc{ContraStop}).}
\label{tab:app_approx_int}
\scriptsize
\setlength{\tabcolsep}{2.2pt}
\resizebox{\textwidth}{!}{%
\begin{tabular}{llcccccccc}
\toprule
\rowcolor{hdrgray} Benchmark & Configuration & Acc (\%) $\uparrow$ & $\Delta$Acc vs.\ BF16 ($p_{\mathrm{BF}}$) & $\Delta$Acc vs.\ Mode ($p_{\mathrm{mode}}$) & Tok (k) $\downarrow$ & Cap (\%) $\downarrow$ & tok/s & $\mathrm{s/cor}$ $\downarrow$ & $S_{\mathrm{mode}}$ ($\times$) $\uparrow$ \\
\midrule
MATH-500 ($M{=}500$) & Exact BF16 + Full (Dyn-KV) & 95.80\pmerr{0.90} & -- & -- & 5.21\pmerr{0.18} & 4.80\pmerr{0.96} & 1436 & 3.78\pmerr{0.15} & 1.00\pmerr{0.00} \\
\rowcolor{ourbluedeep}  & Exact BF16 + \textsc{ContraStop} (Dyn-KV) & 95.20\pmerr{0.96} & -0.60\pmerr{0.72} (0.581) & -0.60\pmerr{0.72} (0.581) & 2.82\pmerr{0.14} & 1.40\pmerr{0.53} & 1505 & 1.97\pmerr{0.11} & 1.92\pmerr{0.07} \\
\rowcolor{failred}  & INT4 (W4A16) + Full (Dyn-KV) & 94.40\pmerr{1.03} & -1.40\pmerr{0.87} (0.167) & -- & 5.72\pmerr{0.18} & 7.00\pmerr{1.14} & 700 & 8.66\pmerr{0.34} & 1.00\pmerr{0.00} \\
\rowcolor{ourblue}  & INT4 (W4A16) + \textsc{ContraStop} (Dyn-KV) & 94.00\pmerr{1.06} & -1.80\pmerr{0.91} (0.078) & -0.40\pmerr{0.63} (0.754) & 2.85\pmerr{0.15} & 1.60\pmerr{0.56} & 713 & 4.25\pmerr{0.24} & 2.04\pmerr{0.06} \\
\rowcolor{failred}  & Quest ($B{=}1024$) + Full (Dyn-KV) & 92.80\pmerr{1.16} & -3.00\pmerr{0.99} (0.004) & -- & 5.87\pmerr{0.21} & 9.80\pmerr{1.33} & 2041 & 3.10\pmerr{0.14} & 1.00\pmerr{0.00} \\
\rowcolor{ourblue}  & Quest ($B{=}1024$) + \textsc{ContraStop} (Dyn-KV) & 94.20\pmerr{1.05} & -1.60\pmerr{0.89} (0.115) & +1.40\pmerr{0.96} (0.210) & 2.69\pmerr{0.12} & 1.20\pmerr{0.49} & 1886 & 1.51\pmerr{0.08} & 2.05\pmerr{0.08} \\
\midrule
GPQA-D ($M{=}198$) & Exact BF16 + Full (Dyn-KV) & 60.10\pmerr{3.49} & -- & -- & 9.50\pmerr{0.32} & 9.60\pmerr{2.10} & 1089 & 14.52\pmerr{1.15} & 1.00\pmerr{0.00} \\
\rowcolor{ourbluedeep}  & Exact BF16 + \textsc{ContraStop} (Dyn-KV) & 59.60\pmerr{3.50} & -0.51\pmerr{2.73} (1.000) & -0.51\pmerr{2.73} (1.000) & 7.18\pmerr{0.23} & 0.51\pmerr{0.51} & 1347 & 8.95\pmerr{0.64} & 1.62\pmerr{0.09} \\
\rowcolor{failred}  & INT4 (W4A16) + Full (Dyn-KV) & 51.01\pmerr{3.56} & -9.09\pmerr{3.37} (0.011) & -- & 9.92\pmerr{0.32} & 12.63\pmerr{2.37} & 599 & 32.49\pmerr{2.91} & 1.00\pmerr{0.00} \\
\rowcolor{ourblue}  & INT4 (W4A16) + \textsc{ContraStop} (Dyn-KV) & 53.03\pmerr{3.56} & -7.07\pmerr{3.69} (0.076) & +2.02\pmerr{2.86} (0.597) & 5.96\pmerr{0.21} & 0.00\pmerr{0.00} & 686 & 16.38\pmerr{1.37} & 1.98\pmerr{0.12} \\
\rowcolor{failred}  & Quest ($B{=}1024$) + Full (Dyn-KV) & 51.01\pmerr{3.56} & -9.09\pmerr{3.05} (0.005) & -- & 11.22\pmerr{0.37} & 36.87\pmerr{3.44} & 1710 & 12.86\pmerr{1.18} & 1.00\pmerr{0.00} \\
\rowcolor{ourblue}  & Quest ($B{=}1024$) + \textsc{ContraStop} (Dyn-KV) & 55.56\pmerr{3.54} & -4.55\pmerr{3.15} (0.200) & +4.55\pmerr{2.98} (0.175) & 7.21\pmerr{0.24} & 2.53\pmerr{1.12} & 1835 & 7.07\pmerr{0.55} & 1.82\pmerr{0.12} \\
\bottomrule
\end{tabular}%
}
\end{table}
\FloatBarrier

\subsection{Difficulty-Stratified Length Inflation and Cap-Cliff Analysis}
\label{app:diff_strat}
Table~\ref{tab:app_diff_strat} stratifies the single-engine \texttt{A100-80GB} intervention by official problem difficulty on \textsc{MATH-500} and exact-BF16 baseline length tertiles on \textsc{GPQA-Diamond}. Under \textsc{Quest} ($B{=}1024$), easy \textsc{MATH-500} problems (Levels~1--2) experience almost no length growth or cap increase, whereas hard problems (Levels~4--5) absorb the bulk of token inflation and double their truncation rate. Crucially, among items solved correctly by exact BF16 but broken by \textsc{Quest}, $19/20$ ($95.00\%$) on \textsc{MATH-500} and $22/28$ ($78.57\%$) on \textsc{GPQA-Diamond} fail specifically by hitting the generation cap $H$; under \texttt{torchao} INT4, the cap-driven share is $7/13$ ($53.85\%$) on \textsc{MATH-500} and $11/32$ ($34.38\%$) on \textsc{GPQA-Diamond}, isolating both length-driven truncation ($b>0$) and direct step-level corruption ($a>0$).
\begin{table}[htbp]
\centering
\caption{Difficulty-stratified breakdown of Exact BF16 vs.\ INT4 (W4A16) and \textsc{Quest} ($B{=}1024$) on \texttt{Qwen3-8B} (\texttt{A100-80GB}, identical Dyn-KV engine; $\mathrm{mean} \pm \mathrm{SE}$). Shaded rows highlight the hardest / longest strata where truncation spikes dominate.}
\label{tab:app_diff_strat}
\scriptsize
\setlength{\tabcolsep}{2.2pt}
\resizebox{\textwidth}{!}{%
\begin{tabular}{llccccccccccc}
\toprule
\rowcolor{hdrgray} & & & \multicolumn{2}{c}{Exact BF16} & \multicolumn{3}{c}{INT4 (W4A16)} & \multicolumn{3}{c}{Quest ($B{=}1024$)} \\
\cmidrule(lr){4-5} \cmidrule(lr){6-8} \cmidrule(lr){9-11}
\rowcolor{hdrgray} Bench. & Stratum & $n$ & Tok (k) & Cap (\%) & Tok (k) & Cap (\%) & $\Delta$Acc (pp) & Tok (k) & Cap (\%) & $\Delta$Acc (pp) \\
\midrule
MATH-500 & Easy (Levels 1--2) & 133 & 2.90\pmerr{0.16} & 0.75\pmerr{0.75} & 3.49\pmerr{0.20} & 1.50\pmerr{1.06} & +0.00\pmerr{0.00} & 3.03\pmerr{0.20} & 0.75\pmerr{0.75} & -0.75\pmerr{0.75} \\
 & Medium (Level 3) & 105 & 4.21\pmerr{0.29} & 0.95\pmerr{0.95} & 4.85\pmerr{0.34} & 4.76\pmerr{2.09} & -0.95\pmerr{1.65} & 4.72\pmerr{0.38} & 5.71\pmerr{2.28} & -0.95\pmerr{2.14} \\
\rowcolor{failred}  & Hard (Levels 4--5) & 262 & 6.78\pmerr{0.27} & 8.40\pmerr{1.72} & 7.21\pmerr{0.27} & 10.69\pmerr{1.91} & -2.29\pmerr{1.52} & 7.77\pmerr{0.32} & 16.03\pmerr{2.27} & -4.96\pmerr{1.64} \\
\midrule
GPQA-D & Short tertile ($\le 6.5$k) & 66 & 4.41\pmerr{0.19} & 0.00\pmerr{0.00} & 5.63\pmerr{0.39} & 0.00\pmerr{0.00} & -6.06\pmerr{3.66} & 6.39\pmerr{0.54} & 10.61\pmerr{3.82} & +0.00\pmerr{3.05} \\
 & Medium tertile ($6.5$--$12.3$k) & 66 & 9.43\pmerr{0.19} & 0.00\pmerr{0.00} & 10.06\pmerr{0.39} & 3.03\pmerr{2.13} & -15.15\pmerr{6.20} & 12.05\pmerr{0.46} & 25.76\pmerr{5.42} & -12.12\pmerr{6.30} \\
\rowcolor{failred}  & Long tertile ($> 12.3$k) & 66 & 14.67\pmerr{0.18} & 30.30\pmerr{5.70} & 14.06\pmerr{0.34} & 34.85\pmerr{5.91} & -6.06\pmerr{7.12} & 15.21\pmerr{0.32} & 75.76\pmerr{5.32} & -15.15\pmerr{5.81} \\
\bottomrule
\end{tabular}%
}
\end{table}
\FloatBarrier

\end{document}